\documentclass[11pt,letterpaper]{article}
\usepackage[T1]{fontenc}
\usepackage{lmodern}
\usepackage[margin=1in]{geometry}
\usepackage{xcolor}
\usepackage[authoryear,round]{natbib}
\usepackage{algorithm,algorithmic}
\usepackage{microtype}
\usepackage{graphicx}
\usepackage{booktabs}
\usepackage{array}
\usepackage{amsmath,amssymb,amsthm,mathtools}
\usepackage[hyperfootnotes=false]{hyperref}

\ExplSyntaxOn
\cs_new_eq:NN \originalemph \emph
\cs_new_protected:Npn \bibemph #1 {
  \tl_set:Nn \l_tmpa_tl {#1}
  \tl_replace_once:Nnn \l_tmpa_tl {Proceedings~of~the~} {Proc.~}
  \exp_args:NV \originalemph \l_tmpa_tl
}
\AddToHook{env/thebibliography/begin}{\cs_set_eq:NN \emph \bibemph}
\ExplSyntaxOff
\definecolor{links}{HTML}{1B4332}
\hypersetup{colorlinks=true,allcolors=links,
  pdftitle={The Serial Sampling Exponent under Functional Inequalities},
  pdfauthor={Zhen Zou, Minze Wang}}

\theoremstyle{plain}
\newtheorem{theorem}{Theorem}
\newtheorem{lemma}{Lemma}
\newtheorem{proposition}{Proposition}
\theoremstyle{definition}
\newtheorem{remark}{Remark}

\theoremstyle{plain}
\newtheorem{applemma}{Lemma}[section]
\newtheorem{appprop}[applemma]{Proposition}

\newcommand{\R}{\mathbb{R}}
\newcommand{\E}{\mathbb{E}}

\newcommand{\TV}{\operatorname{TV}}
\newcommand{\Ent}{\operatorname{Ent}}
\newcommand{\Var}{\operatorname{Var}}
\newcommand{\Cov}{\operatorname{Cov}}
\newcommand{\Lip}{\operatorname{Lip}}
\newcommand{\op}{\mathrm{op}}
\newcommand{\Ncal}{\mathcal{N}}
\newcommand{\Rcal}{\mathcal{R}}
\newcommand{\Mpar}{\mathsf{M}}

\title{\textbf{The Serial Sampling Exponent\\under Functional Inequalities}}
\author{Zhen Zou \and Minze Wang}
\date{}
\begin{document}
\maketitle
\vspace{-1.8em}
\begin{abstract}
The minimax cost of one sample in $d$ dimensions is $\exp((\log d)^{1/2+o(1)})$ serial score queries at fixed conditioning and total variation (TV) error $1/10$. We prove this rate under strong log-concavity (SLC), a log-Sobolev inequality (LSI), or a Poincar\'e inequality (PI) with a warm start. Peng and Wu concurrently prove the SLC exponent. We show that this exponent persists for nonconvex LSI and PI-only targets with at least $3^d$ strict local minima and $\Omega(d)$ negative-curvature directions at typical points. A randomized proximal sampler needs only scores. The lower bound holds even with potential values and a superpolynomial batch of free draws from an unknown warm law. Below our query threshold, returning the first draw is asymptotically minimax. For warm-to-target density ratios in $[l,U]$ with fixed $0\le l<1<U<\infty$, the limiting minimax TV error is $(1-l)(U-1)/(U-l)$. Under SLC, knowing the parameters of an $M$-warm Gaussian permits sampling with $O_M(1)$ potential evaluations.
\end{abstract}

\section{Introduction}\label{sec:intro}

A sampler for $\pi_V(dx)\propto e^{-V(x)}\,dx$ on $\R^d$ can query the score $-\nabla V(x)$ adaptively. At fixed condition number $\kappa=L/\alpha$ and total variation (TV) tolerance $\varepsilon$, how many queries does one draw require?

The log-Sobolev inequality (LSI) and Poincar\'e inequality (PI) control diffusion convergence and concentration \citep{gross1975logarithmic,bakry1985diffusions,otto2000generalization,villani2009optimal}. Both allow multiple modes, whose relative masses a sampler must recover.

Classical Langevin, Metropolis-adjusted, and log-concave MCMC methods incur polynomial dimension dependence \citep{roberts1996exponential,lovasz2007geometry,dalalyan2017theoretical,durmus2017nonasymptotic,cheng2018underdamped,wibisono2018sampling,dwivedi2019logconcave,shen2019randomized,vempala2019rapid,chewi2024logconcave}, as do standard proximal samplers based on restricted Gaussian oracles \citep{lee2021structured,chen2022improved,altschuler2023shifted}. Recent work showed that serial adaptive sampling is nevertheless subpolynomial in dimension: \citet{openai} obtained a fixed-exponent upper bound $C_\nu d^\nu$ for every $\nu>0$ under strong log-concavity (SLC) alongside an $\Omega(\log d)$ Gaussian lower bound (with onset thresholds studied by \citealp{wang}), and \citet{guo} extended $C_\nu d^\nu$ to LSI and warm-start PI targets via the proximal observation chain. Conversely, \citet{zhou} proved an $\exp(\Omega((\log d)^{1/3}))$ lower bound for $C^\infty$ targets even with one unknown warm draw.

Concurrently, \citet[Thms.~1, 3, 4]{pengwu} prove exponent $1/2$ for SLC. Their expected lower bound at TV $1/4$ with one warm draw applies at $1/10$, and their gradient upper bound covers $(0,1/4]$. Their local sampler combines the single-trace method of \citet{wupeng} with independent center copies and weighted sensitivity bounds.

\begin{figure}[t]
\centering
\includegraphics[width=\linewidth]{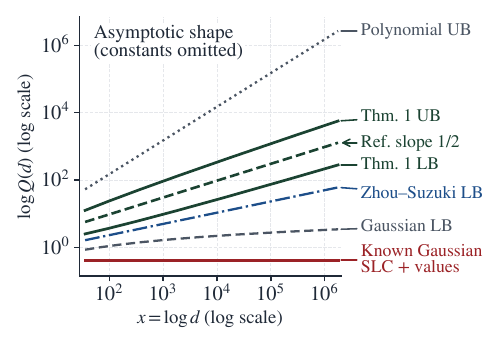}
\caption{Asymptotic shapes at fixed conditioning and TV $1/10$. The curves omit construction constants. In~\eqref{eq:hn_def}, $h=2$ first becomes possible at $x=\log d=4\times10^6\log 2\approx 2.77\times10^6$, beyond the last labeled tick. The solid green bounds on $\log Q$ scale as $\sqrt{x\log x}$ and $\sqrt{x/\log x}$ (Theorem~\ref{thm:main}). Both slopes approach $1/2$. The dashed green reference has constant slope $1/2$. Red shows the $O_M(1)$ cap for a known $M$-warm Gaussian under SLC with values (Theorem~\ref{thm:known}).}
\label{fig:hero}
\end{figure}

\paragraph{Main contributions.}
Hard SLC instances already belong to the larger LSI and PI classes. That inclusion leaves open whether an algorithm can use negative curvature to locate the modes on genuinely nonconvex instances. We construct multimodal instances on which the exponent stays at $1/2$ under LSI and warm PI, including PI without LSI (Theorem~\ref{thm:main}, Figure~\ref{fig:hero}, Table~\ref{tab:master}).
\begin{enumerate}\setlength{\itemsep}{0.5pt}\setlength{\topsep}{1.5pt}
 \item \emph{Matching exponents.} A randomized score-only sampler for $C^2$ potentials achieves the upper bound with a fixed query cap. The lower bound holds in expectation even for $C^\infty$ targets with potential values and a superpolynomial batch of unknown warm draws.
 \item \emph{Warm starts.} Below our query threshold, the first draw is asymptotically minimax for an unknown warm law (Theorem~\ref{thm:risk}). Under SLC, a known $M$-warm Gaussian and values suffice for $O_M(1)$ queries (Theorem~\ref{thm:known}).
 \item \emph{Multimodal targets.} Our nonconvex examples have at least $3^d$ strict local minima and negative curvature in a positive fraction of directions at typical points.
 \item \emph{Adaptive queries.} A rank-$2q$ trace bound handles $q$ arbitrarily close queries (Lemma~\ref{lem:trace_main}). A joint Gaussian tilt accounts for the whole warm batch.
\end{enumerate}

\paragraph{Related work and scope.}
We fix $\kappa=O(1)$. Lower bounds in $\kappa$ appear in \citet{chewi} and \citet{zhou}, the latter linear under LSI. Diffusion and flow-matching algorithms use time-indexed learned scores \citep{albergo,chen,oko,pool,easy,localization,jl,lc,baliga}. Parallel and Picard methods study speedups across rounds \citep{para,picard,gcc,dogariu,kw,xp}. We allow arbitrary rounds \citep{dogariu} and query the original score. Access to smoothed scores defines a different oracle \citep{liu}. Exponential lower bounds in \citet{he} allow targets without a fixed functional-inequality rate. Our nonconvex LSI construction uses the two-scale method of \citet{twoscale}.

\section{Model and Main Results}\label{sec:main}

A measurable algorithm with private randomness and unrestricted computation queries arbitrary points $x\in\R^d$ adaptively. The \emph{value-and-gradient} oracle returns $(V(x),\nabla V(x))$ exactly. The \emph{score-only} oracle returns $-\nabla V(x)$. For every admissible input, the output $X$ must satisfy
\[
 \TV(\mathcal{L}(X),\pi_V)=\sup_E|\Pr(X\in E)-\pi_V(E)|\le 1/10.
\]
We take $V$ smooth ($C^\infty$) with $V(0)=0$, $\nabla V(0)=0$ and finite normalizing integral.

Write $Q_{\mathrm{exp}}(d)$ for the infimum of worst-case expected query counts over accurate algorithms. The expectation includes private randomness and any random starts. Write $Q_{\mathrm{cap}}(d)$ for the smallest integer cap sufficient on every execution.

A \emph{warm input} consists of i.i.d.\ draws from one unknown law $\nu$ with $d\nu/d\pi_V\le 3$. The algorithm cannot evaluate $\nu$. The density bound limits how much $\nu$ can oversample a region. It still allows $\nu$ to miss some regions altogether. Using natural logarithms, set
\begin{equation}\label{eq:hn_def}
 h=\max\{j\in\mathbb{Z}_{\ge 1}:10^6 j^2\log j\le\log d\},\;
 n=\lceil e^{h^3}\rceil.
\end{equation}
The hierarchy has depth $h=\Theta(\sqrt{\log d/\log\log d})$ and $h+1$ levels indexed by $0,\ldots,h$. The batch size $n$ eventually exceeds every fixed power of $d$.

At rate $\alpha>0$, LSI means $\Ent_{\pi_V}(f^2)\le \frac{2}{\alpha}\E_{\pi_V}|\nabla f|^2$ and PI means $\Var_{\pi_V}(f)\le \frac{1}{\alpha}\E_{\pi_V}|\nabla f|^2$.

The sampler breaks a global draw into small, nearly Gaussian steps. The hard targets hide information at successive scales, so reaching a new level away from the starts requires twice as many proposals.

\begin{theorem}[Serial sampling exponent]\label{thm:main}
For either oracle (score-only or value-and-gradient) and all sufficiently large $d$,
\begin{align}\label{eq:main_bounds}
 \exp\!\left(c\sqrt{\frac{\log d}{\log\log d}}\right)
 &\le Q_{\mathrm{exp}}(d)\le Q_{\mathrm{cap}}(d)\notag\\
 &\le \exp\!\left(C\sqrt{\log d\,\log\log d}\right)
\end{align}
uniformly across the following three models, with absolute constants $c,C>0$:
\begin{enumerate}\setlength{\itemsep}{0pt}\setlength{\topsep}{2pt}
 \item \textbf{Strong log-concavity (SLC):} $I\preceq\nabla^2 V\preceq 2I$, with $0$ to $n$ free warm draws.
 \item \textbf{Log-Sobolev inequality (LSI):} LSI at rate $1/4$ with $\|\nabla^2 V\|_{\op}\le 14$, with $0$ to $n$ free warm draws.
 \item \textbf{Warm Poincar\'e inequality (Warm PI):} PI at rate $1/10$ with $\|\nabla^2 V\|_{\op}\le 14$, with $1$ to $n$ free warm draws.
\end{enumerate}
Consequently, for either budget $Q\in\{Q_{\mathrm{exp}},Q_{\mathrm{cap}}\}$,
\begin{equation}\label{eq:main_exp}
 \boxed{\displaystyle\lim_{d\to\infty}\frac{\log\log Q(d)}{\log\log d}=\frac{1}{2}.}
\end{equation}
\end{theorem}

\begin{remark}[Multimodal nonconvex subclasses and PI initialization]\label{rem:subclasses}
All three lower bounds in Theorem~\ref{thm:main} hold on \emph{even} $C^\infty$ targets with unique global minimum at $0$ and mean $0$, paired, when draws are supplied, with smooth positive even initializers satisfying $d\pi_V/d\nu\le 100$. In Models~2 and~3, they hold even with at least $3^d$ strict local minima and at least $d/100$ Hessian eigenvalues below $-4$ with target probability $1-e^{-\Omega(d)}$. In Model~3, we may additionally require failure of LSI at every positive rate. Hence every corresponding subclass shares the exponent $1/2$. Our upper bound in Theorem~\ref{thm:main} applies to all $C^2$ potentials. Model~3 requires at least one warm draw in the upper proof, and we do not assert a cold PI upper bound from a stationary point.
\end{remark}

The proved bounds on $\log Q$ differ by a factor $O(\log\log d)$. Proposition~\ref{prop:gap_main} limits scalar tuning for our fixed amplitudes and binary recursion.

How many queries does it take to improve on returning the first warm draw? The next result gives the limiting risk even when the sampler has many draws to choose from.

\begin{theorem}[Warm-start minimax TV risk]\label{thm:risk}
In each model of Theorem~\ref{thm:main}, supply between $1$ and $n$ i.i.d.\ draws and replace the warmth condition by $l\le d\nu/d\pi_V\le U$ for fixed constants $0\le l<1<U<\infty$. The minimax TV error under any deterministic query cap below $2^{h-1}$, or any worst-case expected query budget $o(2^h)$, converges as $d\to\infty$ to
\begin{equation}\label{eq:delta_risk}
 \Delta(l,U)=\frac{(1-l)(U-1)}{U-l}.
\end{equation}
For $\varepsilon\ge\Delta(l,U)$ the first draw suffices in every dimension. For fixed $0<\varepsilon<\Delta(l,U)$,~\eqref{eq:main_exp} holds. Both conclusions and the risk limit hold on the target subclasses of Remark~\ref{rem:subclasses} with smooth positive even initializers. These statements do not impose the reverse bound $d\pi_V/d\nu\le100$. If it is imposed, replace $l$ throughout by $\max\{l,0.01\}$.
\end{theorem}

\begin{theorem}[Known constant-warm Gaussian collapse]\label{thm:known}
For each fixed known $M\ge 1$, in Model~1 ($I\preceq\nabla^2 V\preceq 2I$), if the parameters of a Gaussian distribution $\gamma$ satisfying $d\gamma/d\pi_V\le M$ are supplied to the algorithm, then a deterministic query cap depending only on $M$ ($O_M(1)$, independent of $d$) suffices using potential values alone.
\end{theorem}

Warm draws give candidate points but leave their bias hidden. Under SLC, a known warm Gaussian lets the sampler compute relative importance weights from potential values. The warmth guarantee matters. A sampler can already simulate any public Gaussian in Model~1.

\paragraph{Two scales.}
Table~\ref{tab:notation} distinguishes the sampler order $k$ from the hierarchy depth $h$.

\begin{table}[t]
\centering
\caption{\textbf{Serial query bounds at fixed conditioning.} The upper rows use TV error $1/10$. The star marks conversion from a deterministic cap to an expected lower bound by truncation. Appendix~\ref{app:warm} gives the truncation argument for Theorems~\ref{thm:main} and~\ref{thm:risk}.}
\label{tab:master}
\vskip 0.03in
\footnotesize
\setlength{\tabcolsep}{3.0pt}
\renewcommand{\arraystretch}{1.06}
\resizebox{\linewidth}{!}{\begin{tabular}{@{}llll@{}}
\toprule
\textbf{Work / Regime} & \textbf{Target Class \& Initial Information} & \textbf{Upper Bound ($Q_{\mathrm{cap}}$)} & \textbf{Lower Bound ($Q_{\mathrm{exp}}$)} \\
\midrule
\citet{openai} & Cold SLC ($C^2$, known mode) & $C_\nu d^\nu$ (all $\nu>0$) & $\Omega(\log d)$ (Gaussian)$^*$ \\
\citet{zhou} & $C^\infty$, $1$ unknown warm draw & -- & $\exp(\Omega((\log d)^{1/3}))$ \\
\citet{guo} & LSI / warm PI ($C^2$) & $C_\nu d^\nu$ (all $\nu>0$) & -- \\
\citet{pengwu} & SLC, one warm draw for lower bound & $\exp(O(\sqrt{\log d\log\log d}))$ & $\exp(\Omega(\sqrt{\log d/\log\log d}))$ \\
\textbf{Thm.~\ref{thm:main}} & SLC, \textbf{nonconvex LSI, warm PI-only} & $\exp(O(\sqrt{\log d\log\log d}))$ & $\exp(\Omega(\sqrt{\log d/\log\log d}))$ \\
\midrule
\textbf{Superpolynomial batch} & Unknown law, $1$ to $\lceil e^{h^3}\rceil$ draws & \multicolumn{2}{l}{Exponent $1/2$ persists in all three models (Thm.~\ref{thm:main})} \\
Risk (Thm.~\ref{thm:risk}) & $l\le d\nu/d\pi_V\le U$ & \multicolumn{2}{l}{Minimax TV $\to\Delta(l,U)$ for cap $q<2^{h-1}$ or expectation $o(2^h)$} \\
\textbf{Known Gaussian} & SLC, $M$-warm $\gamma$, values only & \multicolumn{2}{l}{$O_M(1)$ queries independent of dimension (Thm.~\ref{thm:known})} \\
\bottomrule
\end{tabular}}
\end{table}

\begin{table}[t]
\centering
\caption{\textbf{Parameters for the sampler (top) and hard instances (bottom).} Letters in parentheses identify appendices.}
\label{tab:notation}
\vskip 0.03in
\footnotesize
\setlength{\tabcolsep}{1.5pt}
\renewcommand{\arraystretch}{1.05}
\begin{tabular}{@{}lll@{}}
\toprule
\textbf{Symbol} & \textbf{Role \& Scale} & \textbf{Local} \\
\midrule
$L_{\mathrm{sm}},\alpha,\kappa$ & $\Lip(\nabla V)\le L_{\mathrm{sm}}$, $\kappa=L_{\mathrm{sm}}/\alpha$ & $L,\alpha,\kappa$ (\ref{app:upper}) \\
$B_{\mathrm{init}},G_0$ & $D_2\le B_{\mathrm{init}}$; init.\ grad.\ $G_0$ & $B,G_0$ (\ref{app:upper}) \\
$\Mpar$ & $10{+}d{+}\kappa{+}\varepsilon^{-1}{+}G_0{+}B_{\mathrm{init}}$ & $M$ (\ref{app:upper}) \\
$k,\delta,A_*$ & $k^2\log k\ge\log\Mpar$, $\delta=k^{-A_*k}$ & (\ref{app:upper}--\ref{app:rep}) \\
$J_{\mathrm{dec}},m_{\mathrm{poly}}$ & $\lceil 12\log_2\Mpar\rceil$ steps, order $k^4$ & $J,m$ (\ref{app:upper},\ref{app:local}) \\
$P_{\mathrm{loc}},J_{\mathrm{cut}},H$ & $k^{C_0}$, cap $10^3k$, ht.\ $10^4k$ & $P,J,H$ (\ref{app:rep}) \\
\midrule
$h,n$ & $\Theta(\sqrt{\log d/\log\log d})$, $\lceil e^{h^3}\rceil$ & (\ref{app:locality}--\ref{app:warm}) \\
$m_{\mathrm{sp}},L_{\mathrm{sp}},P_{\mathrm{sp}}$ & Freq.\ $h^3$, $h^6$, $h^{18}$ & $m,L,P$ (\ref{app:locality}--\ref{app:converse}) \\
$\epsilon_{\mathrm{sp}},K,B_{\mathrm{ld}}$ & $h^{-12}$, $h^{50}$, $h^{1000h}$ & $\epsilon,K,B$ (\ref{app:locality}--\ref{app:converse}) \\
$t_0,M$ & Scale $1/24$; warmth $M$ & $t,M$ (\ref{app:geometry},\ref{app:gaussian}) \\
\bottomrule
\end{tabular}
\end{table}

\section{Uniform Stretched-Exponential Upper Bound}\label{sec:upper}

Our randomized score-only sampler has a deterministic query cap. Let $V\in C^2(\R^d)$ satisfy $\Lip(\nabla V)\le L_{\mathrm{sm}}$ with a normalizable target $\pi_V$ obeying LSI or PI at public rate $\alpha>0$, $\kappa=L_{\mathrm{sm}}/\alpha\ge 1$, and TV tolerance $0<\varepsilon\le 1/10$. Under LSI, we are given a public reference point $x_0$ and bound $G_0\ge|\nabla V(x_0)|^2/L_{\mathrm{sm}}$. Under PI, we receive one draw from $\lambda_0$ with known $D_2(\lambda_0\|\pi_V)=\log(1+\chi^2(\lambda_0\|\pi_V))\le B_{\mathrm{init}}$ ($B_{\mathrm{init}}\ge 1$). Set
\begin{equation}\label{eq:Mpar_def}
\begin{aligned}
 \Mpar&=10+d+\kappa+\varepsilon^{-1}+G_0+B_{\mathrm{init}},\\
 \Rcal(\Mpar)&=\exp\!\bigl(C\sqrt{\log\Mpar\log\log\Mpar}\bigr),
\end{aligned}
\end{equation}
with the unused input ($B_{\mathrm{init}}$ under LSI, $G_0$ under PI) set to $0$.

\begin{theorem}[Uniform upper bound under LSI and warm PI]\label{thm:upper_main}
For a sufficiently large absolute constant $C>0$, Algorithm~\ref{alg:sampler} achieves $\TV(\mathcal{L}(\widehat{X}),\pi_V)\le\varepsilon$ using deterministic score-query caps at most
\begin{equation}\label{eq:upper_caps}
 \kappa\Rcal(\Mpar)\ \text{(LSI)},\quad
 \kappa\bigl(B_{\mathrm{init}}+\log(8/\varepsilon)\bigr)\Rcal(\Mpar)\ \text{(PI)}.
\end{equation}
\end{theorem}

We obtain the upper bound in Theorem~\ref{thm:main} directly from Theorem~\ref{thm:upper_main}: we apply the LSI case at $x_0=0$ in Models~1 and~2 (since $I\preceq\nabla^2 V$ implies LSI at rate~$1$), and apply the PI case with $B_{\mathrm{init}}=2$ in Model~3 (since $d\nu/d\pi_V\le 3\implies D_2\le\log 3$), ignoring any extra draws.

\subsection{Sampling Through Noisy Observations}

The sampler follows the proximal observation chain of \citet{guo}, building on \citet{lee2021structured,chen2022improved}. It tracks a noisy observation, using the same local routine to advance the chain and to remove the noise at the end. The local routine uses the transport and stationary flows of \citet{openai}.

\paragraph{Moving between observations.}
Rescale by $\sqrt{L_{\mathrm{sm}}}$ and translate $x_0$ to $0$ under LSI. Then $\Lip(\nabla V)\le 1$ and the functional rate is $1/\kappa$. Write $\pi$ for the rescaled target. The ideal chain alternates the conditionals of $X\sim\pi$ and $Y=X+\sqrt{t}\,G$ with independent $G\sim\Ncal(0,I)$. Given $Y=y$, the next observation has law $y+\sqrt{t}\,S$, where
\[
 S\sim\nu_y*\Ncal(0,I),\qquad F_y(z)=V(y+\sqrt{t}\,z),
\]
and $\nu_y(dz)\propto\exp(-|z|^2/2-F_y(z))\,dz$.

The quadratic term is what lets the method handle multiple modes. Since $\Lip(\nabla F_y)\le t\le1/2$, the Hessian of this local potential lies between $(1-t)I$ and $(1+t)I$ even when $V$ is nonconvex. One local sampler therefore serves all three models.

\paragraph{Balancing accuracy and cost.}
A smaller $t$ makes local sampling easier but slows mixing. Choose the least $k\ge k_0$ with $k^2\log k\ge\log\Mpar$ and set $t=\delta=k^{-A_*k}$ (Appendix~\ref{app:rep}). This gives $\delta^k\le\Mpar^{-A_*}$ while both $t^{-1}$ and $k^{O(k)}$ stay within $\Rcal(\Mpar)$.

Use a Gaussian start under LSI and the supplied draw under PI. Each exact step contracts KL divergence under LSI or $\chi^2$ under PI by a factor at most $(1+t/(3\kappa))^{-1}$. After the $N$ steps in Algorithm~\ref{alg:sampler}, the observation is within $\varepsilon/4$ of stationarity in TV (Appendix~\ref{app:upper}, Lemma~\ref{lem:upper_conv}).

To account for approximate steps, replace the last transition first and work backwards. Each replacement then sees the exact input law. Controlling the root mean square (RMS) gradient along this ideal chain limits the cumulative TV error to $CN\delta^k\Mpar$ (Appendix~\ref{app:upper}, Lemma~\ref{lem:upper_grad}).

\paragraph{Decoding the final observation.}
Completing the square after each noisy observation reduces the residual scale by a factor of $\sqrt{2}$. After $J_{\mathrm{dec}}=\lceil 12\log_2\Mpar\rceil$ stages the scale is at most $\Mpar^{-6}$, so replacing the latent vector by a fresh Gaussian costs $O(\Mpar^{-5})$ in TV (Appendix~\ref{app:upper}, Lemma~\ref{lem:upper_decode}).

\paragraph{The local guarantee.}
Both operations require a noisy draw with an error bound uniform in $k$ and $d$.

\begin{theorem}[Uniform local noisy sampler]\label{thm:local_main}
There exist absolute constants $A_*,C_*>0$ and an absolute threshold $k_0$ such that for all integers $k\ge k_0$, $\delta=k^{-A_*k}$, all dimensions $d\ge 1$, and every $F\in C^2(\R^d)$ with $\Lip(\nabla F)\le\delta$, letting $\nu(dz)\propto \exp(-|z|^2/2-F(z))\,dz$, the routine \textup{\textsc{LocalNoisySample}}$(F,k)$ (Algorithm~\ref{alg:sampler}, Part~B) makes at most $k^{O(k)}$ adaptive queries to $\nabla F$ and outputs $S$ satisfying
\begin{equation}\label{eq:local_thm}
 \TV\bigl(\mathcal{L}(S),\,\nu*\Ncal(0,I)\bigr)\le 2C_*\delta^k\bigl(\sqrt{d}+|\nabla F(0)|\bigr).
\end{equation}
\end{theorem}

Each call to $\nabla F_y$ uses one score query. Thus the full cap is $(N+J_{\mathrm{dec}})k^{O(k)}$. The same choice of $k$ that makes the local errors summable keeps this cost within~\eqref{eq:upper_caps}.

Three steps turn a continuous flow into score queries.
\begin{enumerate}\setlength{\itemsep}{0.5pt}\setlength{\topsep}{1.5pt}
 \item \emph{Keep one dimension factor.} We adapt the single-trace argument of \citet{wupeng} and \citet{pengwu} to RMS Frobenius norms. Closing one trace for the whole expression pays $\sqrt d$ just once (Appendix~\ref{app:local}, Lemma~\ref{lem:int_expr}).
 \item \emph{Discretize the flows.} Chebyshev--Lobatto interpolation and Picard iteration express the sample and mean maps as circuits of width $P_{\mathrm{loc}}=k^{C_0}$. The remaining unknowns are conditional means at intermediate centers (Appendix~\ref{app:local}, Lemma~\ref{lem:cir_interface}).
 \item \emph{Shifted slots.} As in \citet{pengwu}, each shifted Gaussian input (a shifted slot) gets its own noisy copy of the center. These copies are independent conditional on the parent anchors. Run child $i$ at zero and give shifted slot $a$ the input
 \begin{equation}\label{eq:slot_inject}
  \mathrm{input}_a = a_*\zeta_a - \frac{v_a}{r_i}\widehat{E}_{ia},\qquad
  a_*=\sqrt{1-v_a^2/(4k^4)},
 \end{equation}
 where $\zeta_a$ is fresh noise, $\widehat E_{ia}$ the center estimate, $v_a$ the shift coefficient and $r_i$ the child scale. The factor $a_*$ offsets the variance of the ideal center noise. A larger weight $w_a$ gives a smaller upper bound on the influence of slot $a$, allowing a coarser estimate. This allocation limits the recursion to height $H=10000k$ and $k^{O(k)}$ queries (Appendix~\ref{app:rep}, Lemmas~\ref{lem:rep_term} and~\ref{lem:rep_cost}).
\end{enumerate}

\begin{algorithm}[!t]
\caption{Proximal Sampling with Independent Centers}
\label{alg:sampler}
\begin{algorithmic}[1]\footnotesize
\STATE \textbf{Input.} Score oracle, $L_{\mathrm{sm}},\alpha,\varepsilon$ and either $(x_0,G_0)$ under LSI or $(X_0,B_{\mathrm{init}})$ under PI, as in Section~\ref{sec:upper}.
\STATE \textbf{Setup.} Compute $\Mpar$ from~\eqref{eq:Mpar_def}. Take the least $k\ge k_0$ with $k^2\log k\ge\log\Mpar$. Set $t=\delta=k^{-A_*k}$ and $J_{\mathrm{dec}}=\lceil12\log_2\Mpar\rceil$.
\STATE Set $N=\lceil100\kappa t^{-1}D\rceil$, with $D=\log\Mpar$ under LSI and $D=B_{\mathrm{init}}+\log(8/\varepsilon)$ under PI.
\STATE \textbf{Part A. Observation chain (Appendix~\ref{app:upper}).} Rescale by $\sqrt{L_{\mathrm{sm}}}$, translating $x_0$ to zero under LSI.
\STATE Take $X_0\sim\Ncal(0,I)$ (LSI) or the warm draw (PI). Set $Y_0=X_0+\sqrt t\,\xi_0$ with independent $\xi_0\sim\Ncal(0,I)$.
\FOR{$n=0,\dots,N-1$}
 \STATE Define $F_{Y_n}(z)=V(Y_n+\sqrt{t}\,z)$.
 \STATE $\widetilde Z_n\leftarrow\textsc{LocalNoisySample}(F_{Y_n},k)$.
 \STATE Set $Y_{n+1}\leftarrow Y_n+\sqrt{t}\,\widetilde Z_n$.
\ENDFOR
\STATE \textbf{Decode.} Start at $x_0'=0$, $r_0=1$.
\FOR{$j=0,\dots,J_{\mathrm{dec}}-1$}
 \STATE Draw $U_j$ by Part~B on $F_{Y_N}(x_j'+r_j\,\cdot)$.
 \STATE Set $x_{j+1}'=x_j'+r_j U_j/2$, $r_{j+1}=r_j/\sqrt{2}$.
\ENDFOR
\STATE Draw an independent $G\sim\Ncal(0,I)$. Use $x_0=0$ for PI.
\STATE Return $\widehat{X}=x_0+L_{\mathrm{sm}}^{-1/2}(Y_N+\sqrt{t}(x_{J_{\mathrm{dec}}}'+r_{J_{\mathrm{dec}}}G))$.
\STATE \textbf{Part B. \mdseries\textsc{LocalNoisySample}\bfseries$(F,k)$ (Appendix~\ref{app:rep}).} Set $g=\nabla F$. Start $S(0,1,1)$ at $(b,p)=(1,k)$, $T=0$. Use fresh independent standard Gaussian vectors for new seed slots. Recurse on sample $S(x,r,\eta)$ or mean $M(x,r,\sigma)$ calls.
\IF{$p\le b$}
 \STATE Return $g(x+rZ)+\sigma G$ ($M$) or $Z-rg(x+rZ)+\frac{\sqrt{3}}{2}\eta G_1+\frac{1}{2}\eta G_2$ ($S$, reserve $\frac{1}{2}\eta G_2$).
\ELSE
 \STATE Build order-$k^4$ Picard circuit (width $\le P_{\mathrm{loc}}$) with children $u_{E_i,r_i}$, shifts $v$ and weights $w_a$. Assign child labels as in Appendix~\ref{app:rep}.
 \STATE Fill unshifted slots with fresh $\zeta_a\sim\Ncal(0,I)$.
 \FOR{each child $i$ and each of its shifted slots $a$}
  \STATE Set $T'=T+g_b+w_a$, $g_b=\max(1,\lfloor b\rfloor)$ and $n_i=r_i/(2k^2)$.
  \IF{$T'\le J_{\mathrm{cut}}=1000k$}
   \STATE Evaluate $\widehat E_{ia}$ at cost $T'$ with noise $n_i$, independently given the anchors.
  \ELSE
   \STATE Set $\widehat E_{ia}=x+r(\ell_i y+m_i G)+n_i\widetilde G$ with fresh $\widetilde G\sim\Ncal(0,I)$.
  \ENDIF
  \STATE Shift slot $a$ at center zero using~\eqref{eq:slot_inject}.
 \ENDFOR
 \STATE Combine child outputs by~\eqref{eq:rep4} in Appendix~\ref{app:rep}. Add the reserve $\frac{1}{2}\eta G_2$ for $S$.
\ENDIF
\end{algorithmic}
\end{algorithm}

\paragraph{Why use a fresh center for each slot?}
The circuit asks for several independent Gaussian inputs shifted by the same unknown center. Reusing one estimate saves queries, but it also gives those inputs a common source of randomness.
Let $G_1,G_2$ be independent standard Gaussian vectors and $\xi\sim\Ncal(0,\sigma^2 I)$ an independent ideal center error, $\sigma=1/(2k^2)$. Sharing $\xi$ in $\widetilde U_a=\mu_\star+\xi+\sqrt{1-\sigma^2}\,G_a$ gives the desired $\Ncal(\mu_\star,I)$ marginals but cross-covariance $\sigma^2 I$.

A joint correction can recover independence. For each coordinate, let $g$ collect the standard Gaussian noises across slots and let $e$ be the corresponding coordinate of $\xi$. For shift vector $v$, the corrected noise is
\[
 ve+(I-\sigma^2vv^\top)^{1/2}g.
\]
Its covariance is $I$ whenever $\sigma^2\|v\|_2^2\le1$, the exact condition for the square root to exist. For $v=(1,1)$ the smallest residual eigenvalue is $1-2\sigma^2>0$. Independent ideal copies in~\eqref{eq:slot_inject} require only $\sigma^2\|v\|_\infty^2\le1$ and allow a separate accuracy budget for each slot \citep[Sec.~9.1]{pengwu}.

\section{Lower Bounds, Warm-Batch Risk, and Nonconvexity}\label{sec:lower}

A typical target draw passes a sequence of hidden tests, which we call gates. A query reveals information about the next gate only after passing the earlier ones. We first show why even a cluster of precise gradient queries can leave a gate hidden, then use this fact to count the proposals needed to pass all the gates.

\subsection{Smooth Spectral Mixture and Rank-\texorpdfstring{$2q$}{2q} Trace Restriction}\label{sec:locality_main}

Throughout Sections~\ref{sec:locality_main}--\ref{sec:converse_main} we take $h$ to be a sufficiently large integer. An algorithm can place queries arbitrarily close together and take differences with arbitrarily large coefficients. To control the information it gains even as the spacing vanishes, we count the rank of a kernel built from the observations.

Use the scales in Table~\ref{tab:notation}. Each of the $m_{\mathrm{sp}}$ components has a distinct frequency $p_j=L_{\mathrm{sp}}j^4$ and a common tail. On a finite-dimensional Euclidean space $E$, form $\mu_j$ by mixing $\Ncal(0,sI_E)$ with the finite measure
\begin{equation}\label{eq:mix_main}
 \delta_{p_j}(ds)+\frac{p_j}{P_{\mathrm{sp}}}\mathcal{L}(S)(ds),\quad
 S=L_{\mathrm{sp}}e^{|Z|},\ Z\sim\Ncal(0,1).
\end{equation}
For unit $v$, the feature $\phi_j(v)(g)=e^{ig\cdot v}$ belongs to $L^2(\mu_j;\mathbb C)$ with the real part of the usual inner product. Its inner product with $\phi_j(w)$ is $C_j(\langle v,w\rangle)$, where
\[
 C_j(t)=e^{p_j(t-1)}+(p_j/P_{\mathrm{sp}})\E e^{S(t-1)}.
\]
Write $c_j=C_j(1)$ and let $f_j$ be the density of $g\cdot w$ under $\mu_j$. The tail gives enough mass along every line to localize a test around $w$ (Appendix~\ref{app:locality}, Lemma~\ref{lem:line_density}). We can then cancel that same tail across components.

For this cancellation, interpolate at zero with weights
\begin{equation}\label{eq:weights_main}
 w_j=\prod_{\ell\ne j}\frac{p_\ell}{p_\ell-p_j},
\end{equation}
which preserve the constant term and cancel powers of $p_j$ of orders $1$ through $m_{\mathrm{sp}}-1$. In particular, $\sum_j w_j=\sum_j w_j c_j=1$ and $|w_j|\le 2\cdot 2^{-(j-1)}$, so $\sum_j|w_j|\le 4$.

The first inequality controls restriction to a line. The second shows how little aggregate derivatives at near sites reveal about a weighted combination of fields, even when the observer also has individual derivatives at far sites.

\begin{lemma}[Rank-$2q$ trace restriction and localized combination]\label{lem:trace_main}
Let $D(g)=\sum_{a=1}^q (b_a+ig\cdot z_a)e^{ig\cdot v_a}$ for arbitrary unit $v_a\in E$, $z_a\in E$, and $b_a\in\mathbb{C}$. Then for every unit $w\in E$,
\begin{equation}\label{eq:rank2q_main}
 \int |D(\xi w)|^2 f_j(\xi)\,d\xi \le 2q \int |D(g)|^2\,d\mu_j(g).
\end{equation}
Moreover, if every observed unit $v_a$ is either \emph{near} ($|v_a-w|\le\epsilon_{\mathrm{sp}}$) or \emph{far} ($|v_a-w|\ge 1/3$), if $z_{aj}\perp v_a$ with $z_{aj}=z_a$ independent of $j$ at every near location, and if $q\le 2^{h+1}$, then for all large $h$,
\begin{multline}\label{eq:loc_comb_main}
 \left|\sum_{j=1}^{m_{\mathrm{sp}}} w_j\left\langle\phi_j(w),\sum_{a=1}^q D_{z_{aj}}\phi_j(v_a)\right\rangle\right|\\
 \le e^{-h^3}\!\left(\sum_{j=1}^{m_{\mathrm{sp}}}\left\|\sum_{a=1}^q D_{z_{aj}}\phi_j(v_a)\right\|_{L^2(\mu_j)}^2\right)^{\!\!1/2}\!\!.
\end{multline}
\end{lemma}

\emph{Proof idea (Appendix~\ref{app:locality}).}
For fixed $(s,\xi)$, the integral kernel $K(x,y)=D(\xi w+x-y)$ on $L^2(\Ncal(0,(s/2)I_{w^\perp}))$ is a sum of at most $2q$ separable kernels (hence algebraic rank at most $2q$) with trace $D(\xi w)$ and squared Hilbert--Schmidt norm $\E|D(\xi w+X-Y)|^2$. Cauchy--Schwarz on singular values gives $|D(\xi w)|^2\le 2q\,\E|D(\xi w+X-Y)|^2$, and integrating over $\xi$ and $s$ yields~\eqref{eq:rank2q_main} regardless of query coalescence. For~\eqref{eq:loc_comb_main}, we introduce Gevrey-2 cutoffs $\chi_F,\chi_N$ and test functions $B_j(t)=w_j\chi_F(t)C_j(t)+\mathbf{1}_{j=1}\chi_N(t)[\sum_\ell w_\ell e^{p_\ell(t-1)}-1]$. Because $\sum_\ell w_\ell p_\ell=0$, the common spectral tail cancels identically at near points, while cancellation of moments of orders $1,\ldots,m_{\mathrm{sp}}-1$ shrinks the near bracket to $e^{-5h^3}$, yielding weighted Fourier norm $\mathcal{N}_j(B_j)\le e^{-3h^3}$ and proving~\eqref{eq:loc_comb_main}.

\subsection{Hidden Tensor-Power Fields and Binary Branching}\label{sec:converse_main}

The gates test directions at successively coarser resolutions. Two proposals separated by more than $\epsilon_{\mathrm{sp}}$ at one level have disjoint unit neighborhoods at the preceding, finer level. This is why the number of required proposals doubles.

We start with either a quadratic or an oscillatory base ($b=1000$, $a\in\{0,12/b^2\}$),
\begin{equation}\label{eq:base_main}
 V_0(x)=\frac{3}{4}|x|^2 + a\sum_{k=1}^d\bigl(1-\cos(bx_k)\bigr),
\end{equation}
with base density $\gamma(dx)\propto e^{-V_0(x)}\,dx$.
For $0\le i\le h$, the tensor map $\psi_i(u)=u^{\otimes N_i}$ with $N_i=2K^{h-i}$ sets the resolution, and $\beta_i=B_{\mathrm{ld}}^{-5(i+1)}$ sets the amplitude ($\beta_h\ge d^{-1/100}$). Table~\ref{tab:notation} gives $K$ and $B_{\mathrm{ld}}$. Draw independent isonormal Gaussian fields $F_{ij}(u)=W_{ij}(\phi_j(\psi_i(u)))$ with covariance $C_j(\langle u,v\rangle^{N_i})$.

Write $u=x/|x|$, $r=|x|/\sqrt d$. The radial cutoffs $\chi,J$ select the shell carrying the mass. The smooth gate $g$ tests whether each field lies near its tilted mean. Appendix~\ref{app:converse} specifies the cutoffs and the odd saturation $\varphi$. Set
\begin{align}
 H_i&=\sqrt{d}\,\chi(r)\sum_j F_{ij}(u),\;\;
 G_i=J(r)\prod_j g\!\bigl(\tfrac{F_{ij}(u)}{\sqrt{d}\,\beta_i}+c_j\bigr),\notag\\
 A_i&=\prod_{a<i}G_a,\;\;
 V(x)=V_0(x)+\sum_{i=0}^h A_i(x)U_i(H_i(x)),\label{eq:pot_main}
\end{align}
where $U_i(s)=d\beta_i^2 B_{\mathrm{ld}}\varphi(s/(d\beta_i B_{\mathrm{ld}}))$. Every sample path is globally $C^\infty$, even, and satisfies $V(0)=0,\nabla V(0)=0$. A point is \emph{successful} at level $i$ if $A_iG_i>0$, which forces $|\sum_j w_j F_{ij}(u)|\ge 0.96\sqrt{d}\,\beta_i$. We write $\mathcal{T}$ for success at level $h$.

Consider any adaptive strategy with $q<2^h$ queries.
\begin{enumerate}\setlength{\itemsep}{1pt}\setlength{\topsep}{2pt}
 \item \emph{Smoothness.} With probability $1-o(1)$, the perturbation $W=V-V_0$ satisfies $\|\nabla^2 W\|_{\op}\le0.01$ everywhere. On this event $\mathcal E$, both bases retain their unique global minimum at zero, and $a=0$ gives $I\preceq\nabla^2 V\preceq 2I$ (Appendix~\ref{app:converse}, Lemma~\ref{lem:hessian_event}).
 \item \emph{Target mass.} Exponential tilting by the linear loads shifts each $F_{ij}(u)$ to mean $-\sqrt d\,\beta_i c_j$, precisely where its gate opens. Thus $\E\pi_V(\mathcal T)=1-o(1)$. Two independent target directions are nearly orthogonal (Appendix~\ref{app:converse}, Lemma~\ref{lem:target_passes}).
 \item \emph{What a query reveals.} At active levels, give the algorithm all component values. A passed gate reveals separate tangential derivatives. A failed gate reveals only their sum, forcing the common coefficients in Lemma~\ref{lem:trace_main}. The decomposition in Appendix~\ref{app:converse}, Lemma~\ref{lem:conditioning} isolates this constraint from information along past query directions.
 \item \emph{Counting proposals.} Set $d_i(u,v)=|\psi_i(u)-\psi_i(v)|$. Without planted starts, on the high-probability event of Appendix~\ref{app:converse}, Lemma~\ref{lem:conditioning}, each success needs two active proposals separated by more than $\epsilon_{\mathrm{sp}}$ within radius $1/2$. A unit ball at level $i-1$ fits inside radius $\epsilon_{\mathrm{sp}}/4$ at level $i$, so the two sets of earlier proposals are disjoint. Induction gives at least $2^{i+1}$ proposals for a success at level $i$, counting the output (Appendix~\ref{app:converse}, Lemma~\ref{lem:branching}).
\end{enumerate}

Warm draws can already pass the gates. Plant $n$ directions $u_a$ with pairwise absolute overlaps at most $d^{-1/4}$ by the shift in Appendix~\ref{app:converse}, Lemma~\ref{lem:multiplant}. For $q<2^{h-1}$, success at distance $D_h(u)=\min_a d_h(u,u_a)\ge 1/h$ from the starts has probability $o(1)$.

\subsection{Superpolynomial Warm Batches and Risk \texorpdfstring{$\Delta(l,U)$}{Delta(l,U)}}\label{sec:warm_main}

For the upper bound in Theorem~\ref{thm:risk}, returning the first warm draw incurs TV error $\E_{\pi_V}(1-d\nu/d\pi_V)_+$, which is bounded by $\Delta(l,U)$ via the chord of the convex function $r\mapsto(1-r)_+$ on $[l,U]$ and the mean-one constraint $\E_{\pi_V}[d\nu/d\pi_V]=1$. For example, with $l=0$ and $U=3$, the unrestricted threshold is $2/3$. Imposing $d\pi_V/d\nu\le100$ forces $d\nu/d\pi_V\ge0.01$, so the first draw already achieves TV error at most $\Delta(0.01,3)=198/299<0.665$.

A sampler can choose a start after seeing the entire batch. We hide a bias that changes little near each start but is nearly independent across starts. Conditioning on the batch lets us analyze the chosen direction without summing an error over every possible choice.

Independently of the target, draw the Gaussian tensor field $T(u)=\langle\Theta,u^{\otimes 2h}\rangle$ (where $\Theta$ has i.i.d.\ $\Ncal(0,1)$ entries). Reweight $\pi_V$ by $b_T(x)=1+\chi(r)(f(T(u))-1)$, $\nu(dx)=b_T(x)\pi_V(dx)/Z_T$, where $f\in[l',U']$ is a smooth even approximation to the two-level step taking value $l'$ on $[-c,c]$ (with $\Pr(|G|\le c)=p_0=(U'-1)/(U'-l')$) and $U'$ for $|s|\ge c+\tau$, for interior constants $l<l'<1<U'<U$.

The reference law draws starts from $\gamma^{\otimes n}$ conditioned on pairwise overlaps $\le d^{-1/4}$. Given these starts, it shifts the target fields by the joint Gaussian tilt and independently reweights $T$ by $\prod_{a=1}^n f(T(u_a))$. Thus $T$ and the transcript are independent conditional on the starts. Appendix~\ref{app:warm}, Lemma~\ref{lem:exp_comp} gives
\begin{equation}\label{eq:exp_comp_main}
 \Pr\nolimits_{\mathrm{actual}}(E)\le (1+o(1))\Pr\nolimits_{\mathrm{ref}}(E)+o(1).
\end{equation}
This holds because the cross-plant field interaction is $n^2 d m_{\mathrm{sp}}(h+1)e^{-3L_{\mathrm{sp}}/4}=o(1)$ and the covariance matrix $\Sigma$ of $(T(u_1),\dots,T(u_n))$ obeys $\|\Sigma-I\|_{\op}\le \eta=n d^{-h/2}=o(n^{-1})$, keeping the joint normalizer $1+o(1)$.

Test $E=\mathcal{T}\cap\{|T(w)|\le c-\tau\}$ at the output direction $w$ (Appendix~\ref{app:warm}, Lemma~\ref{lem:post_batch}). Its average target mass is at least $\Pr(|G|\le c-\tau)-o(1)$. For $q<2^{h-1}$, Appendix~\ref{app:converse}, Lemma~\ref{lem:multiplant} gives
\[
 \Pr_{\mathrm{ref}}\bigl(\mathcal T\cap\{D_h(w)\ge 1/h\}\bigr)=o(1).
\]
Condition on the starts, target fields and private seed. This fixes $w$ and a nearest start $a$ (breaking ties by index) without seeing $T$. On $D_h(w)<1/h$, the prior variance of $T(w)-T(u_a)$ is at most $hD_h(w)^2\le 1/h$. Its conditional second moment after reweighting is at most $C/h$. Hence the conditional probability of crossing from $|T(u_a)|>c$ to $|T(w)|\le c-\tau$ is at most $C/(h\tau^2)$. The reweighted marginal assigns $|T(u_a)|\le c$ probability at most $l'p_0/z+o(1)$, where $z=\E f(G)$. Combining the near and far events yields $\Pr_{\mathrm{ref}}(E)\le l'p_0/z+o(1)$ without a union bound over starts. Taking $d\to\infty$, then $\tau\downarrow0$, then $(l',U')\to(l,U)$ gives risk $\Delta(l,U)$. Markov truncation before query $2^{h-1}$ gives the expected-budget result. Taking $l=0.01,U=3$ gives $\Delta=198/299>0.1$.

\subsection{Multimodal Nonconvexity: LSI (\texorpdfstring{$1/4$}{1/4}) vs.\ PI-Only (\texorpdfstring{$1/10$}{1/10})}\label{sec:geom_main}

The oscillatory base changes the landscape throughout the shell where the target concentrates. For $a=12/b^2$ and $b=1000$, each coordinate contributes three strict local minima where $W$ vanishes. Their $3^d$ combinations lie in $\{|x|\le 0.6\sqrt d\}$. On $\mathcal E$, the Hessian has at least $d/100$ Hessian eigenvalues below $-4$ with target probability $1-e^{-\Omega(d)}$ (Appendix~\ref{app:geometry}, Lemma~\ref{lem:multimodal_geo}).

The total oscillation $2ad$ grows with $d$. We control each coordinate separately, then combine the bounds by the two-scale method of \citet{twoscale}. Take $Y=X+\sqrt{t_0}\,G$ with $t_0=1/24$.
\begin{enumerate}\setlength{\itemsep}{1pt}\setlength{\topsep}{2pt}
 \item \emph{Conditional gap.} Write $e=0.01$. The conditional curvature bound $m=13.49$ gives $t_0^{-1}-t_0^{-2}/m<0$. Each one-dimensional full conditional has PI rate $g_0=(24+1.5-e)e^{-2a}$. The integrated Bochner identity charges at most $2e$ for the off-diagonal Hessian in operator norm, giving $g_*=g_0-2e>25.46$ (Appendix~\ref{app:geometry}, Lemma~\ref{lem:cond_gap}).
 \item \emph{Global LSI.} The law of $Y$ now has curvature bounded below by $\rho=t_0^{-1}-t_0^{-2}/g_*>1.37$. Splitting entropy and applying the conditional mean-shift estimate~\eqref{eq:meanshift_app} gives inverse LSI rate at most $m^{-1}+\rho^{-1}(mt_0)^{-2}<4$ (Appendix~\ref{app:geometry}, Lemma~\ref{lem:lift_lsi}).
 \item \emph{PI without LSI.} Beyond $4\sqrt d$, smoothly replacing the quadratic radial term by a linear tail rules out every positive LSI rate. A Hardy bound preserves PI at rate $1/10$. The target and the entire warm batch change by only $e^{-\Omega(d)}$ in TV, so data processing transfers the lower bound (Appendix~\ref{app:geometry}, Lemma~\ref{lem:pi_no_lsi}).
\end{enumerate}

\section{Known-Gaussian Collapse and Scale Barrier}\label{sec:gaussian_gap}

\subsection{Proof Sketch of Theorem~\ref{thm:known} (Known \texorpdfstring{$M$}{M}-Warm Gaussian)}\label{sec:known_sketch}

Under Model~1 ($I\preceq\nabla^2 V\preceq 2I$) with a known Gaussian $\gamma$ (potential $U$, precision matrix $A$) satisfying $d\gamma/d\pi_V\le M$, we prove an $O_M(1)$ value-only cap in two steps (Appendix~\ref{app:gaussian}).

First, diagonalizing $A$ gives eigenvalues $a_i\le 2M^2$ by comparing 1D marginal peaks (each 1D conditional of $\pi_V$ peaks at most at $\sqrt{2/(2\pi_{\mathrm{c}})}$, ruling out singular Gaussians). Transporting $X\sim\gamma$ to $Y=T(X)\sim\pi_V$ via the increasing triangular conditional-quantile (Knothe--Rosenblatt) map $T$ (with inverse $S$) yields conditional target curvatures in $[3/4,2]$ (via conditional PI after subtracting $1.5I$). For any scalar potential $H$ with curvature in $[l,u]$, its density-at-quantile profile $J$ vanishes at $0,1$ and obeys $J''=-H''/J$, forcing $\sqrt{l}J_0\le J\le\sqrt{u}J_0$ against the standard Gaussian profile $J_0$ and hence $\sqrt{a_i/2}\le \lambda_i=\partial_i T_i(X)\le\sqrt{4a_i/3}\le 2M^2$ (with $\partial_i S_i(Y)=1/\lambda_i$). Writing $B_H(y,x)=H(y)-H(x)-\nabla H(x)\cdot(y-x)$ and $j(v)=v-1-\log v$, telescoping conditional densities ($\pi_V(Y)\prod_i\lambda_i=\gamma(X)$) and integrating linear terms by parts give the symmetric decomposition
\begin{align}
 D_{\mathrm{KL}}(\pi_V\|\gamma) &= \E\Bigl[B_U(Y,X)+\sum\nolimits_i j(\lambda_i)\Bigr],\notag\\
 D_{\mathrm{KL}}(\gamma\|\pi_V) &= \E\Bigl[B_V(X,Y)+\sum\nolimits_i j(1/\lambda_i)\Bigr].\label{eq:kl_decomp_main}
\end{align}
Comparing Bregman terms via $A\preceq 2M^2\nabla^2 V$ and applying $j(v)\le\max(1,v)j(1/v)$ reverses relative entropy (Appendix~\ref{app:gaussian}, Lemma~\ref{lem:kl_reverse}):
\begin{equation}\label{eq:kl_rev_main}
 D_{\mathrm{KL}}(\pi_V\|\gamma)\le 2M^2 D_{\mathrm{KL}}(\gamma\|\pi_V)\le 2M^2\log M.
\end{equation}

Second, drawing $N$ i.i.d.\ proposals from $\gamma$ and selecting one with probability proportional to $\exp(U-V)$ (one value query per proposal, no normalizing constant needed) has TV error bounded by $\E|\bar{w}-1|\le\sqrt{K/N}+2(2M^2\log M+1)/\log K$ (truncating at $K>1$ and using $\E_{\pi_V}(\log w)_-\le 1/e$, Appendix~\ref{app:gaussian}, Lemma~\ref{lem:snis_known}). Setting $\log K=50(2M^2\log M+1)$ and $N=\lceil 400K\rceil$ achieves $\TV\le 1/10$ in $O_M(1)$ queries. Intuitively, knowing $(U,A)$ exposes the principal axes of the warm Gaussian, so diagonalizing $A$ prevents hidden skinny directions from inflating likelihood ratios. Because each 1D conditional profile obeys $\sqrt{l}J_0\le J\le\sqrt{u}J_0$, our coordinatewise slope bounds $\lambda_i\le 2M^2$ turn forward warmth into the dimension-free entropy reversal~\eqref{eq:kl_rev_main}, letting self-normalized importance sampling bypass score exploration entirely.

\subsection{Conformal Scale Constraint on Scalar Localization}\label{sec:gap_main}

What limits improvements to the lower bound on $\log Q$ in~\eqref{eq:main_bounds}? The scalar part of our trace test in Section~\ref{sec:locality_main} is a signed Laplace transform $F(x)=\sum_j w_j e^{-p_j x}$ ($x=1-\langle v,w\rangle$) that must stay near~$1$ on $(0,a]$ and near~$0$ on $[b,\infty)$ while cancelling the shared tail.

\begin{proposition}[Conformal scale barrier]\label{prop:gap_main}
Let $F$ be holomorphic and bounded by $A\ge 1$ on $\{\Re z>0\}$. If $0<a<b$ and $H>0$ satisfy $|1-F(x)|\le e^{-H}$ on $(0,a]$ and $|F(x)|\le e^{-H}$ on $[b,\infty)$, then
\begin{equation}\label{eq:gap_bound_main}
 \frac{b}{a}\ge\left(\frac{2H}{\pi\log(2(1+A))}\right)^{\!2}.
\end{equation}
Conversely, for every integer $H\ge 2$ and $1\le D\le H$, signed exponential sums with $\sum_j|w_j|\le e^D$, $F(0)=1$, and $b/a=O((H/D)^2)$ attain this order (via Chebyshev extrema on $[3H,3H(1+4H^2/D^2)]$).
\end{proposition}

\emph{Mechanism and consequence (Appendix~\ref{app:gap}).}
The slit-plane map $z\mapsto\sqrt{z^2-a^2}$ sends $\{\Re z>0\}\setminus(0,a]$ onto the right half-plane with harmonic measure $\omega(x)=\frac{2}{\pi}\arcsin(a/x)$ on $(0,a]$. Applying the two-constants bound to $1-F(z)$ and $F(ab/z)$ at $x=\sqrt{ab}$ yields $1\le 2(1+A)\exp(-(2H/\pi)\sqrt{a/b})$, proving~\eqref{eq:gap_bound_main}. Conversely, $H+1$ frequencies at Chebyshev extrema on $[L,P]$ ($L=3H$, $P=L(1+4H^2/D^2)$) yield alternating Lagrange weights with $\sum_j|w_j|=\cosh(H\operatorname{arcosh}\frac{P+L}{P-L})\le e^D$, giving $|F|\le e^{D-3H}$ on $[1,\infty)$ and $|F-1|\le e^{-H}$ on $|x|\le H/(100P)$ while cancelling any $p_j/P$ tail.

For fixed $b$, $a\asymp\epsilon_{\mathrm{sp}}^2$, $H\gtrsim\log d$ and $\sum|w_j|=O(1)$, Proposition~\ref{prop:gap_main} forces $\epsilon_{\mathrm{sp}}=O(1/\log d)$. We evaluate parent distance $\sqrt{2(1-2^{-1/K})}$ on the unit child boundary and show that nesting inside parent radius $\epsilon_{\mathrm{sp}}/4$ requires $K\gtrsim\epsilon_{\mathrm{sp}}^{-2}$ ($\log K=\Omega(\log\log d)$). The fixed amplitude prescription $\beta_h=(K^{20h})^{-5(h+1)}$ and the requirement $\sqrt{d}\beta_h\ge1$ imply
\[
 100h(h+1)\log K\le \tfrac12\log d.
\]
Thus $h^2\log\log d=O(\log d)$. The binary recursion gives a query lower bound of order $2^h$, so tuning the scalar frequencies alone cannot improve the order of the resulting bound on $\log Q$. This argument places no restriction on the ratio of the actual expected and capped complexities.

\section{Summary and Open Problems}\label{sec:discussion}

The exponent $1/2$ persists across SLC, multimodal LSI and warm PI. An unknown warm law can hide its bias across a superpolynomial batch. Under SLC, a known warm Gaussian allows resampling with $O_M(1)$ value queries.

Conditioning on a noisy observation makes each local law strongly log-concave. The same idea gives the conditional spectral gap used to certify LSI on the hard instances.

Can a new hierarchy or tighter slot analysis close the $O(\log\log d)$ gap on $\log Q$? Joint $(\kappa,d)$ optimality remains open \citep{chewi,zhou}. Under PI, an arbitrary stationary point alone gives no uniform bound \citep[Thm.~11]{guo}. For smooth PI targets at fixed conditioning, what is the optimal rate given a global minimizer? Other questions concern higher-order oracles, time-indexed diffusion samplers \citep{easy,localization,xp} and explicit non-Gaussian warm proposals.

\clearpage
\section*{Impact Statement}
This paper presents work whose goal is to advance the field of Machine Learning. There are many potential societal consequences of our work, none which we feel must be specifically highlighted here.

\section*{AI Disclosure Statement}
Generative AI assisted with editing the manuscript and proofs, checking mathematical arguments and citations, revising the plotting code, and inspecting the compiled figures and page layout.

% Allow slight right-edge flexibility around unbreakable bibliography entries.
\AddToHookNext{cmd/bibitem/before}{\setlength{\rightskip}{0pt plus 0.8em}}
\bibliography{references}
\bibliographystyle{plainnat}

\newpage
\appendix
\numberwithin{equation}{section}

% =========================================================================
% APPENDIX A: SMOOTH SPECTRAL MIXTURE AND TRACE RESTRICTION
% =========================================================================
\section{Smooth Spectral Mixture and Dimension-Free Trace Restriction}\label{app:locality}

This appendix supplies the complete proof of Lemma~\ref{lem:trace_main} (Section~\ref{sec:locality_main}). It replaces a comparison of two entire observation subspaces by a deterministic estimate for a particular linear combination of gate energies that is uniform in the dimension of the feature space, the spacings, and the coefficients of the observations. \emph{Local notation note:} throughout Appendices~\ref{app:locality}--\ref{app:converse}, $m=h^3$, $L=h^6$, $P=Lm^4=h^{18}$, and $\epsilon=h^{-12}$ denote the lower-bound spectral parameters (cf.\ Table~\ref{tab:notation}).

\subsection{Parameters, Spectral Kernels, and Line Density}

For an integer $h$ tending to infinity, put $m=h^3$, $L=h^6$, $p_j=Lj^4$ for $1\le j\le m$, $P=Lm^4=h^{18}$, and $\epsilon=h^{-12}$. On a finite-dimensional Euclidean space $E$, let $\mu_j$ be the finite measure obtained by mixing centered Gaussian vectors of covariance $sI_E$ with mixing measure
\[
 \delta_{p_j}(ds)+(p_j/P)\,\mathcal{L}(S)(ds),\qquad S=L\exp(|Z|),\quad Z\sim\Ncal(0,1).
\]
In the real Hilbert space of complex functions of $g$ square integrable for $\mu_j$, use the real part of the usual inner product. The feature $\phi_j(v)(g)=e^{ig\cdot v}$ for unit $v$ has inner product with $\phi_j(w)$ given by $C_j(\langle v,w\rangle)$, where
\[
 C_j(t)=e^{p_j(t-1)}+(p_j/P)H(t),\qquad H(t)=\E e^{S(t-1)}\quad(t\le 1),\qquad c_j=C_j(1)=1+p_j/P.
\]
Each feature has continuous Hilbert derivatives of every order on the ambient space. Indeed, $\E S^b\le 2L^b e^{b^2/2}$ for every $b\ge 0$, and differentiation multiplies by a polynomial in Gaussian coordinates, so dominated convergence applies at every fixed order. For a tangent vector $z\perp v$, $\langle\phi_j(w),D_z\phi_j(v)\rangle=C_j'(\langle v,w\rangle)\langle w,z\rangle$.

\begin{applemma}[Line density lower bound]\label{lem:line_density}
For a fixed unit $w\in E$, let $f_j$ be the density of $g\cdot w$ under $\mu_j$. There exists an absolute constant $C>0$ such that
\begin{equation}\label{eq:line_density}
 f_j(\xi)\ge C^{-1}h^{-C}\exp\bigl[-C\log^2(2+|\xi|)\bigr]\qquad(\xi\in\R).
\end{equation}
\end{applemma}
\begin{proof}
Set $a=\log(1+\xi^2/L)$ and restrict $|Z|$ to $[a,a+1]$. This costs at most a factor $C\exp((a+1)^2/2)$ in reciprocal probability. On this interval the Gaussian density at $\xi$ is at least $c/(L+\xi^2)^{1/2}$, and $p_j/P\ge h^{-12}$. Combining these factors yields~\eqref{eq:line_density}.
\end{proof}

\subsection{Dimension-Free Rank-\texorpdfstring{$2q$}{2q} Trace Restriction}

For arbitrary unit locations $v_a$, arbitrary vectors $z_a\in E$, and coefficients $b_a\in\mathbb{C}$ ($1\le a\le q$), set
\[
 D(g)=\sum_{a=1}^q (b_a+ig\cdot z_a)e^{ig\cdot v_a}.
\]

\begin{applemma}[Rank-$2q$ trace restriction]\label{lem:rank2q_app}
For every unit $w\in E$ and every $1\le j\le m$,
\begin{equation}\label{eq:rank2q_app}
 \int |D(\xi w)|^2 f_j(\xi)\,d\xi\le 2q\int |D(g)|^2\,d\mu_j(g).
\end{equation}
Consequently, for any smooth compactly supported $B:\R\to\R$ with Fourier transform $B(t)=\int \widehat{B}(\xi)e^{i\xi t}\,d\xi$ and weighted norm $\mathcal{N}_j(B)^2=\int |\widehat{B}(\xi)|^2/f_j(\xi)\,d\xi$,
\begin{equation}\label{eq:test_bound_app}
 \left|\sum_{a=1}^q B'(\langle w,v_a\rangle)\langle w,z_a\rangle\right|
 \le \sqrt{2q}\,\mathcal{N}_j(B)\left\|\sum_{a=1}^q D_{z_a}\phi_j(v_a)\right\|_{L^2(\mu_j)}.
\end{equation}
\end{applemma}
\begin{proof}
Fix $s>0$ and $\xi\in\R$, and let $\gamma$ be the centered Gaussian on $w^\perp$ with covariance $(s/2)I$. Consider the integral kernel $K(x,y)=D(\xi w+x-y)$ on $L^2(\gamma;\mathbb{C})$. It is a sum of at most $2q$ separable kernels: in each summand the exponential $e^{i(\xi w+x-y)\cdot v_a}$ separates and the affine factor $b_a+i(\xi w+x-y)\cdot z_a$ is the sum of a function of $x$ and a function of $y$. Thus the algebraic rank of $K$ is at most $2q$. Its trace equals $D(\xi w)$ by integrating the diagonal (valid term by term for separable kernels), and its squared Hilbert--Schmidt norm is $\E|D(\xi w+X-Y)|^2$ for independent $X,Y\sim\gamma$. By Cauchy--Schwarz on singular values, the trace is bounded in modulus by $\sqrt{2q}$ times the Hilbert--Schmidt norm. Integrating first against $\xi\sim\Ncal(0,s)$ and then against the mixing measure, and noting that $X-Y$ has covariance $sI$ on $w^\perp$, proves~\eqref{eq:rank2q_app} (covering coincident locations and a zero-dimensional complement as well). Taking $b_a=0$, applying Fourier inversion, Cauchy--Schwarz, and~\eqref{eq:rank2q_app} yields~\eqref{eq:test_bound_app}.
\end{proof}

\begin{applemma}[Gevrey-2 weighted norm estimate]\label{lem:gevrey_norm}
If $B:\R\to\R$ is supported on an interval of length at most $4$ and $\|B^{(n)}\|_\infty\le MR^n(n!)^2$ for every $n\ge 0$ and some $R\ge 1$, then
\begin{equation}\label{eq:gevrey_norm}
 \mathcal{N}_j(B)\le C M h^C \exp\bigl(C\log^2(2R)\bigr).
\end{equation}
\end{applemma}
\begin{proof}
Integrating by parts $n=\lfloor\sqrt{|\xi|/(4R)}\rfloor$ times gives $|\widehat{B}(\xi)|\le CM e^{-c\sqrt{|\xi|/R}}$ using $n!\le n^n$. Substituting $\xi=Ry$ in $\mathcal{N}_j(B)^2$ and applying~\eqref{eq:line_density} together with $\log(2+R|y|)\le\log R+\log(2+|y|)$, the remaining integral over $y$ is finite because $\sqrt{|y|}$ dominates every fixed power of $\log(2+|y|)$.
\end{proof}

\subsection{Localized Linear Combination}

Set $w_j=\prod_{\ell\ne j}\frac{p_\ell}{p_\ell-p_j}$. These interpolate evaluation at zero, so $\sum_j w_j=1$, $\sum_j w_j p_j^v=0$ for $1\le v<m$, and $\sum_j w_j c_j=1$. The degree-$(m-1)$ interpolant of $x^m$ is $x^m-\prod_j(x-p_j)$, so $\sum_j w_j p_j^m=(-1)^{m-1}\prod_j p_j\ne0$. Moreover,
\begin{equation}\label{eq:weight_decay}
 |w_j|=\frac{2(m!)^2}{(m-j)!(m+j)!}\prod_{\ell\ne j}\frac{\ell^2}{\ell^2+j^2}\le 2\cdot 2^{-(j-1)},\qquad \sum_{j=1}^m |w_j|\le 4.
\end{equation}
The first equality follows by factoring the difference of squares in the product over $\ell^2/|\ell^2-j^2|$, and each $\ell<j$ contributes at most $1/2$ to the remaining product.

\begin{applemma}[Localized linear combination; proves Lemma~\ref{lem:trace_main}]\label{lem:loc_comb_app}
Let $w\in E$ be a unit test location and suppose every observed unit $v_a$ ($1\le a\le q$) is either \textbf{near} ($|v_a-w|\le\epsilon$) or \textbf{far} ($|v_a-w|\ge 1/3$). For each $j$, suppose $z_{aj}\perp v_a$ and, at every near location, $z_{aj}=z_a$ is independent of $j$ (far locations may have arbitrary component-specific tangent vectors). Then for $q\le 2^{h+1}$ and all sufficiently large $h$,
\begin{equation}\label{eq:loc_comb_app}
 \left|\sum_{j=1}^m w_j\left\langle\phi_j(w),\sum_{a=1}^q D_{z_{aj}}\phi_j(v_a)\right\rangle\right|
 \le e^{-h^3}\left(\sum_{j=1}^m\left\|\sum_{a=1}^q D_{z_{aj}}\phi_j(v_a)\right\|_{L^2(\mu_j)}^2\right)^{\!1/2}.
\end{equation}
\end{applemma}
\begin{proof}
Let $\chi_F$ be a fixed smooth cutoff equal to $1$ on $[-1,1-1/18]$ and supported inside $(-2,1-1/36)$. Let $\chi_N(t)=\chi((t-1)/\epsilon^2)$ for a fixed smooth cutoff $\chi$ supported in $(-1,1)$ equal to $1$ on $[-1/2,1/2]$. Choose both fixed cutoffs of Gevrey order two, with derivatives bounded by $C^{n+1}(n!)^2$. To construct them, start with $b(t)=e^{-1/t}$ on $t>0$ (zero for $t\le 0$): Cauchy's formula on the complex disk of radius $t/2$ bounds its derivatives by $n!(2/t)^n e^{-c/t}$, which vanish at zero and have the required supremum by optimization; integrating $b(t)b(1-t)$ and normalizing yields a step, and fixed affine changes and products preserve Gevrey-2 bounds by Leibniz's rule. Define
\[
 B_j(t)=w_j\chi_F(t)C_j(t)+\mathbf{1}_{j=1}\chi_N(t)\left[\sum_{\ell=1}^m w_\ell e^{p_\ell(t-1)}-1\right],
\]
extending the first product by zero outside the indicated support without evaluating $C_j$ at $t>1$. At far points, $B_j'=w_j C_j'$. At near points, $\sum_j B_j'=\sum_j w_j C_j'$ because the common tail $(p_j/P)H'(t)$ cancels identically via $\sum_j w_j p_j=0$. Thus the sum on the left of~\eqref{eq:loc_comb_app} is unchanged when $w_j C_j'$ is replaced by $B_j'$.

On the far support, the analytic factors extend to complex disks of radius $1/72$ with modulus at most $2e^{-L/72}$ by the spectral lower endpoint $L=h^6$. In the near variable $z=(t-1)/\epsilon^2$, moment cancellation up to order $m-1$ bounds the bracket on $|z|\le 2$ in modulus by
\[
 4e^{2P\epsilon^2}\frac{(2P\epsilon^2)^m}{m!},
\]
where $P\epsilon^2=h^{-6}$. Both bounds are below $e^{-5h^3}$ eventually. Applying Cauchy's formula on radius~$1$ in $z$ on the real near support and on the stated far disks, followed by the product rule, yields the Gevrey-2 derivative bound of Lemma~\ref{lem:gevrey_norm} with $M=e^{-4h^3}$ and $R=Ch^{24}$. Hence $\mathcal{N}_j(B_j)\le e^{-3h^3}$ eventually. Applying~\eqref{eq:test_bound_app}, Cauchy--Schwarz over $j$, and absorbing $\sqrt{2qm}$ proves~\eqref{eq:loc_comb_app} without any lower bound on query spacing.
\end{proof}

% =========================================================================
% APPENDIX B: HIDDEN FIELDS AND BINARY BRANCHING
% =========================================================================
\section{Hidden Tensor-Power Fields and Binary Branching}\label{app:converse}

This appendix establishes the complete adaptive query lower bound for the Gaussian-field ensemble on either of the two public base potentials
\[
 V_0(x)=\tfrac{3}{4}|x|^2+a\sum_{k=1}^d\bigl(1-\cos(bx_k)\bigr),\qquad b=1000,\qquad a\in\{0,\,12/b^2\},
\]
with base density $\gamma(dx)\propto e^{-V_0(x)}\,dx$. \emph{Local notation note:} $m=h^3$, $L=h^6$, $P=h^{18}$, $\epsilon=h^{-12}$, $K=h^{50}$, $B=h^{1000h}$, and $\beta_i=B^{-5(i+1)}$ are local to this appendix.

\subsection{Ensemble Definition and Uniform Global Hessian Event}

Let $h=\max\{j\in\mathbb{Z}_{\ge 1}:10^6 j^2\log j\le\log d\}$, so $h=\Theta(\sqrt{\log d/\log\log d})$ and $\log d=O(h^2\log h)$. Use the kernels $C_j$, features $\phi_j$, weights $w_j$, and variances $c_j$ of Appendix~\ref{app:locality}. Set
\[
 K=h^{50},\qquad N_i=2K^{h-i},\qquad \psi_i(u)=u^{\otimes N_i},\qquad B=h^{1000h},\qquad \beta_i=B^{-5(i+1)}\qquad(0\le i\le h),
\]
where $u\in S^{d-1}$ and the feature space is $E_i=(\R^d)^{\otimes N_i}$ (finite-dimensional). By the defining inequality for $h$, $\beta_h\ge d^{-1/100}$ for $h\ge 1$.

Independently for all $i,j$, take a real isonormal Gaussian process $W_{ij}$ on the real feature Hilbert space of Appendix~\ref{app:locality} (constructed via independent standard normals on a countable orthonormal basis with $L^2$ convergence) and write
\[
 F_{ij}(u)=W_{ij}(\phi_j(\psi_i(u))),\qquad \E[F_{ij}(u)F_{ij}(v)]=C_j(\langle u,v\rangle^{N_i}).
\]
Let $\chi,J:[0,\infty)\to[0,1]$ be fixed smooth radial cutoffs with $\chi=1$ on $[0.7,0.95]$ supported in $(0.6,1.05)$, and $J=1$ on $[0.75,0.9]$ supported in $(0.7,0.95)$. Let $g$ be a fixed smooth cutoff equal to $1$ on $[-0.005,0.005]$, zero off $(-0.01,0.01)$, with $0\le g\le 1$. Fix an even $b_0\in C^\infty(\R,[0,1])$ equal to $1$ on $[-1,1]$ and supported in $(-5/4,5/4)$. Then $\varphi(t)=\int_0^t b_0(s)\,ds$ is smooth and odd, equals $t$ on $[-1,1]$, and satisfies $0\le\varphi'\le 1$, $|\varphi|\le 2$, and $\|\varphi''\|_\infty=\|b_0'\|_\infty<\infty$. For $x\ne 0$, let $u=x/|x|$, $r=|x|/\sqrt{d}$, and set
\[
 H_i=\sqrt{d}\,\chi(r)\sum_{j=1}^m F_{ij}(u),\qquad
 G_i=J(r)\prod_{j=1}^m g\!\left(\frac{F_{ij}(u)}{\sqrt{d}\,\beta_i}+c_j\right),\qquad
 A_i=\prod_{a<i}G_a,
\]
with $G_i=H_i=0$ at $x=0$. Define
\begin{equation}\label{eq:pot_app}
 U_i(s)=d\beta_i^2 B\,\varphi\!\left(\frac{s}{d\beta_i B}\right),\qquad
 V(x)=V_0(x)+W(x),\qquad W(x)=\sum_{i=0}^h A_i(x)U_i(H_i(x)).
\end{equation}
A point is \emph{active} at level $i$ if $A_i>0$, and \emph{successful} there if also $G_i>0$. The testing event $\mathcal{T}$ is success at level $h$ (false at $0$). Because $\sum_j w_j c_j=1$ and $\sum_j|w_j|\le 4$, every successful point at level $i$ satisfies
\begin{equation}\label{eq:succ_lb}
 \left|\sum_{j=1}^m w_j F_{ij}(u)\right|\ge 0.96\sqrt{d}\,\beta_i.
\end{equation}

\begin{applemma}[Global $C^\infty$ regularity and uniform Hessian bound]\label{lem:hessian_event}
The fields $\{F_{ij}\}$ admit simultaneous $C^\infty$ even versions yielding global $C^\infty(\R^d)$ even realizations of $V$ with $V(0)=0,\nabla V(0)=0$. Moreover, with probability $1-o(1)$, the event $\mathcal{E}=\{\|\nabla^2 W(x)\|_{\op}\le 0.01\ \forall x\in\R^d\}$ holds; on $\mathcal{E}$, $V$ has unique global minimum at $0$, and when $a=0$ it satisfies $I\preceq\nabla^2 V\preceq 2I$.
\end{applemma}
\begin{proof}
On $1/2\le|x|\le 2$, $u=x/|x|$ has bounded derivatives through order three, derivatives of order $a\le 3$ of $\psi_i(u)$ have multilinear norm at most $CN_i^a$, and derivatives of $\phi_j$ in unit directions through order $a\le 3$ have Hilbert norm at most $CP^{a/2}$ by Gaussian moments and integration of $s^a$ against the mixing measure. Hence the composed feature through order three has multilinear Hilbert norms bounded by $M=h^{170h}$ for large $h$ (since $N_i\le 2h^{50h}$), independent of $\dim(E_i)$.

For any fixed order, the next Hilbert derivative is bounded on the annulus by the all-moments property and compactness, giving local Lipschitz increments in RMS and continuous versions via Kolmogorov's criterion on countably many compact coordinate boxes. Sample derivatives match Hilbert derivatives along rational coordinate segments by $L^2$ linearity and continuity of the isonormal map, extending everywhere by continuity. Intersecting over all orders, extending radially on $\R^d\setminus\{0\}$, and multiplying by the radial cutoff supported on $r\in[0.6,1.05]$ yields global $C^\infty(\R^d)$ even paths vanishing near~$0$.

At $|x|=1$, index the feature derivatives of order $a\in\{0,1,2\}$ by $a$ unit argument directions. Their Gaussian processes have RMS $\le M$ and increment RMS $\le CM$ times product Euclidean distance. A $2^{-s}$-net of this product of at most three unit spheres has size $\le(C2^s)^{3d}$ by volume packing. Bounding values at scale $s=0$ by $C'M\sqrt{d}$ and adjacent-net increments (within $3\cdot 2^{-s}$) by $C'M2^{-s}\sqrt{d(s+1)}$ fails with probability $\le e^{-d}$ per process for large $C'$; summing over scales yields suprema $\le CM\sqrt{d}$, and a union bound over $(h+1)m$ fields and three orders costs $o(1)$.

On this event, with $D=h^{200h}$, homogeneity and radial cutoffs give $|H_i|\le dD$, $|\nabla H_i|\le\sqrt{d}\,D$, $\|\nabla^2 H_i\|_{\op}\le D$, and
\[
 |\nabla G_i|\le \frac{D}{\sqrt{d}\,\beta_i},\qquad \|\nabla^2 G_i\|_{\op}\le \frac{D^2}{d\beta_i^2},
\]
since first angular derivatives are $\le CM/(\sqrt{d}\,\beta_i)$, second are $\le CM/(d\beta_i)$, and products have $\le C(m+1)^2$ terms. The same bounds for $A_i$ hold with $D/\beta_i$ replaced by $H_i'=\sum_{a<i}D/\beta_a$ (empty sum $0$), obeying $\beta_i H_i'\le hDB^{-5}$. Since $|U_i(H_i)|\le 2d\beta_i^2 B$, $|\nabla U_i(H_i)|\le \beta_i\sqrt{d}\,D$, and $|U_i''(s)|\le\|\varphi''\|_\infty/(dB)\le C/(dB)$ (giving $\|\nabla^2 U_i(H_i)\|_{\op}\le\beta_i D+CD^2/B$), each load $A_i U_i(H_i)$ has Hessian norm at most
\[
 \beta_i D+\frac{CD^2}{B}+2\beta_i D H_i'+2B(\beta_i H_i')^2=o\!\left(\frac{1}{h+1}\right).
\]
Thus $\|\nabla^2 W\|_{\op}\le 0.01$ globally with probability $1-o(1)$. Since $V_0(x)\ge 0.75|x|^2$ and $|W(x)|\le 0.005|x|^2$ on $\mathcal{E}$, $0$ is the unique global minimum, and for $a=0$, $I\preceq\nabla^2 V\preceq 2I$.
\end{proof}

\subsection{Target Concentration and Directional Separation}

Let $Z=\int \exp(-W(x))\,\gamma(dx)$, and let $Z_g$ restrict the integral to the \emph{good set} where $r\in[0.75,0.9]$ and $|F_{ij}(u)+\sqrt{d}\,\beta_i c_j|\le 0.005\sqrt{d}\,\beta_i$ for all $i,j$. Put $v=\sum_{j=1}^m c_j\le 2m$ and $M_0=\exp(dv\sum_{i=0}^h\beta_i^2/2)$. Say a quantity is \emph{negligible} if it is $o(n^{-D})$ for every fixed $D>0$ (recall $n=\lceil e^{h^3}\rceil$).

\begin{applemma}[Target mass and directional separation]\label{lem:target_passes}
We have $\E(Z_g/M_0-1)^2+\E[(Z-Z_g)/M_0]\le e^{-cL}$. In particular, $Z/M_0-1$ is negligible in $L^1$, $\E\pi_V(\text{good set}^c)$ is negligible, $\E\pi_V(\mathcal{T})=1-o(1)$, and the expected probability that two independent draws from $\pi_V$ have absolute directional overlap $|\langle u,v'\rangle|>d^{-1/4}$ is negligible.
\end{applemma}
\begin{proof}
On the good set all gates equal~$1$, $\chi=1$, and $|H_i|\le 3md\beta_i\le d\beta_i B$, so all loads are linear. At fixed $u$, the independent centered normals $F_{ij}(u)$ of variance $c_j$ shift under exponential tilting by the linear loads to means $-\sqrt{d}\,\beta_i c_j$ with unchanged variances. Because $\sqrt{d}\,\beta_h\ge d^{0.49}$ and each coordinate of $\gamma$ has density ratio to $\Ncal(0,2/3)$ in $[e^{-2a},e^{2a}]$ (so its square has mean strictly in $(0.75^2,0.9^2)$ and an exponential moment), Gaussian tails and radius concentration give $\E Z_g\ge(1-e^{-cd^{0.98}})M_0$. Moreover, for two independent base directions $u,v'$, exponential Markov on the sum of independent centered coordinate products (using $2|xy|\le x^2+y^2$ for an exponential moment) and the radius lower bound give
\begin{equation}\label{eq:base_overlap}
 \Pr(|\langle u,v'\rangle|>t)\le Ce^{-cdt^2}\qquad(0<t\le 1).
\end{equation}

At any fixed $x$, conditioning on lower-index fields fixes $A_i\in[0,1]$ and leaves $H_i$ a symmetric Gaussian of variance $\le dv$; since $|U_i(s)|\le\beta_i|s|$ and $U_i$ is odd, $\E e^{-A_i U_i(H_i)}=\E\cosh(A_i U_i(H_i))\le e^{dv\beta_i^2/2}$. Integrating levels downward gives $\E Z\le M_0$.

For $\E Z_g^2$, linearity on the good set and dropping indicators after replacing the exponent by the angular linear formula yields
\[
 \frac{\E Z_g^2}{M_0^2}\le \E\exp\!\left(d\sum_{i=0}^h\beta_i^2\sum_{j=1}^m C_j(\langle u,v'\rangle^{N_i})\right).
\]
For $|\langle u,v'\rangle|\le 1/2$, the exponent is at most $2dm(h+1)e^{-3L/4}\le e^{-L/2}$ (since $\log d=O(h^2\log h)$). On the complement, the exponent is at most $2dm(h+1)\beta_0^2=o(d)$ while the probability is $e^{-\Omega(d)}$ by~\eqref{eq:base_overlap}. Hence $\E(Z_g/M_0-1)^2+\E[(Z-Z_g)/M_0]\le e^{-cL}$. Splitting at $Z=M_0/2$ makes $Z/M_0-1$ negligible in $L^1$ and $\E\pi_V(\text{good set}^c)$ negligible, giving $\E\pi_V(\mathcal{T})=1-o(1)$. Restricting two independent draws to the good set and $Z\ge M_0/2$ and adding the overlap indicator $|\langle u,v'\rangle|>d^{-1/4}$ gains $Ce^{-c\sqrt{d}}$ below overlap $1/2$ and uses the same $e^{-\Omega(d)}$ bound above $1/2$.
\end{proof}

\subsection{Stronger Transcript, Adaptive Conditioning, and Branching}

Fix a measurable strategy with at most $q<2^h$ physical queries (padded at~$0$ so all histories have length $q$, with the final output regarded as a $(q+1)$-st proposal tested \emph{before} any measurements there). Allow arbitrary fixed, known smooth shifts of the fields (possibly depending on an initially fixed list of points); all Gaussian statements below concern the centered fields after subtracting these shifts.

At any nonzero query, process levels in increasing order while the point is active: reveal all individual values $F_{ij}(u)$; if $G_i>0$, reveal individual tangential derivatives for all $j$ and proceed to $i+1$; otherwise reveal only the tangential derivatives of $\sum_j F_{ij}$ and stop. At~$0$, no measurement is needed. This richer transcript reproduces the exact value-and-gradient oracle because a vanishing gate has zero gradient by smooth nonnegativity, killing all subsequent loads and first derivatives.

\begin{applemma}[Adaptive Gaussian conditioning and orthogonal decomposition]\label{lem:conditioning}
For each level $i$, let $W$ be the span of measured representers in the direct sum of the $m$ feature Hilbert spaces, and $X_W$ the embedded vector of observed Gaussian coefficients. Performing a causal orthogonal decomposition $X_W=X_{\mathrm{small}}+X_{\mathrm{tan}}$---at each active query step $b$ with direction $u_b$ and $D_{u_b}=\mathrm{span}\{u_1,\dots,u_b\}$ (determined before query $b$'s derivatives are read), placing query $b$'s value innovations and derivative innovations along $D_{u_b}\cap u_b^\perp$ into $X_{\mathrm{small}}$, and its derivative innovations along $z\perp D_{u_b}$ into $X_{\mathrm{tan}}$---satisfies:
\begin{enumerate}\setlength{\itemsep}{1pt}
 \item With probability $1-o(1)$ uniformly over strategies, simultaneously for all prefixes, levels, and individual test residuals before a level's measurement,
 \begin{equation}\label{eq:cond_norms}
  |X_{\mathrm{small}}|\le d^{1/10},\qquad |X_{\mathrm{tan}}|\le d^{3/5},
 \end{equation}
 and every individual conditional value residual has modulus at most $d^{1/10}$. Denote this event by $\mathcal{H}$.
 \item The $j$-th component of $X_{\mathrm{tan}}$ has the exact form $\sum_a D_{z_{aj}}\phi_j(v_a)$ with $v_a=\psi_i(u_a)$ and $z_{aj}$ tangent at $v_a$ (the image of an angular tangent under $D\psi_i(u_a)$), common across $j$ at every failed-gate site ($G_i=0$), with no value representers appearing.
\end{enumerate}
\end{applemma}
\begin{proof}
Conditioning on the private seed and inducting on scalar observations via Gram--Schmidt (skipping zero residuals) gives conditional mean $\langle X_W,v\rangle$ and conditional covariance $\langle P_{W^\perp}v,P_{W^\perp}v'\rangle$, with zero cross-covariance across levels. Realizing the fields and continuous first derivatives on the compact sphere via a countable dense evaluation set determines the conditional kernel rigorously for any history-measurable sites by Hilbert-norm continuity of the feature maps, without requiring an infinite-dimensional identity-covariance vector.

For Property~1, at every prefix $\dim(X_{\mathrm{small}})\le m(q+q^2)$ per level and total observed dimension is $\le mq(d+1)$. Each residual subspace is selected before its Gaussian coefficients are read (the derivative batch type is chosen after values, before derivatives), so expected squared norm equals dimension. Monotonicity by orthogonality and Markov's inequality at the end (using $q,m,h=d^{o(1)}$) give~\eqref{eq:cond_norms}. Before measuring level $i$ at a proposed point (or final output), conditional residual variances are $\le c_j\le 2$; a Gaussian tail and union bound over $(q+1)(h+1)m$ tests bound all residuals by $d^{1/10}$ w.p.\ $1-o(1)$.

For Property~2, at query step $b$, fix unit $z\perp D_{u_b}$. Differentiating $C_j(\langle u,u'\rangle^{N_i})$ once and twice shows that the derivative along $z$ at $u_b$ is orthogonal to all values at $u_1,\dots,u_b$ and all derivatives along $v\perp z$ at $u_1,\dots,u_b$ (hence to all of $W_{\mathrm{small}}$ up to step $b$ and all earlier derivatives not along $z$). Different $j$ are orthogonal, and every earlier derivative batch splits into $z$ and $z^\perp$ preserving its aggregate or individual pattern. Hence projecting a new $z$-derivative onto the past uses only earlier $z$-derivatives (all from $D_{u_a}^\perp\supseteq D_{u_b}^\perp$), and mutually orthogonal $z\in D_{u_b}^\perp$ yield orthogonal spaces. Summing these orthogonal innovations across steps $b$ gives the stated raw-derivative representation with no value terms.
\end{proof}

Write $d_i(u,v)=|\psi_i(u)-\psi_i(v)|$ for the chord pseudometric, counting only nonzero proposals (including the output as the last proposal).

\begin{applemma}[Local certificate and binary branching]\label{lem:branching}
With zero shifts, on $\mathcal{H}$, every successful proposal $u$ at level $i$ has at least $2^{i+1}$ distinct proposal indices up to its time within $d_i$-distance $1$ of $u$. Consequently, for $q<2^h$, the final output passes $\mathcal{T}$ with probability $o(1)$.
\end{applemma}
\begin{proof}
First, on $\mathcal{H}$, a successful proposal $u$ at level $i$ is impossible if all earlier active sites at level $i$ are either within $d_i$-distance $\epsilon$ and unsuccessful, or at $d_i$-distance $\ge 1/3$. Indeed, all near derivative measurements then share the common component pattern required by~\eqref{eq:loc_comb_app} of Lemma~\ref{lem:loc_comb_app}. Hence the weighted conditional mean from $X_{\mathrm{tan}}$ has modulus $\le e^{-h^3}d^{3/5}$, $X_{\mathrm{small}}$ costs $\le 4\sqrt{2}\,d^{1/10}$ by~\eqref{eq:cond_norms}, and the residuals cost $\le 4d^{1/10}$, totaling $o(\sqrt{d}\,\beta_i)$ (since $\sqrt{d}\,\beta_i\ge d^{0.49}$), contradicting~\eqref{eq:succ_lb}. (With no earlier sites, the same contradiction holds immediately.)

Therefore, for every successful proposal $u$ at level $i$, among active proposals up to and including $u$ in the closed $d_i$-ball of radius $1/2$ about $u$, two must be separated by $>\epsilon$ (otherwise the first successful proposal in that ball would have all earlier active sites inside the ball within $\epsilon$ and unsuccessful, and all outside at distance $\ge 1/2-\epsilon\ge 1/3$).

For $i\ge 1$, $d_{i-1}(v,z)\le 1/2$ implies $(1-d_i(v,z)^2/2)^K\ge 7/8$ (inner products are nonnegative by even powers), hence $d_i(v,z)\le\sqrt{2\log(8/7)/K}<\epsilon/4$; similarly $d_{i-1}(v,z)\le 1$ implies $d_i(v,z)\le\sqrt{2\log 2/K}<\epsilon/4$. We now induct on $i$: at $i=0$, the two separated active proposals suffice. For $i\ge 1$, the two separated active proposals in the $d_i$-ball of radius $1/2$ are successful at level $i-1$, so by induction each has $\ge 2^i$ distinct proposals within $d_{i-1}$-radius $1$, hence within $d_i$-radius $\epsilon/4$. By separation $>\epsilon$, these two sets are disjoint and lie within $d_i$-radius $1/2+\epsilon/4<1$ of $u$, giving $\ge 2^{i+1}$ proposals. If the final output passes $\mathcal{T}$, then $q+1\ge 2^{h+1}$ on $\mathcal{H}$, contradicting $q<2^h$.
\end{proof}

\begin{applemma}[Localization with $n$ planted directions]\label{lem:multiplant}
Fix any tuple of $n$ nonzero directions $u_1,\dots,u_n\in S^{d-1}$ with pairwise absolute overlaps $|\langle u_a,u_{a'}\rangle|\le d^{-1/4}$, and shift each field $F_{ij}(u)$ by the deterministic mean shift
\begin{equation}\label{eq:plant_shift}
 -\sqrt{d}\,\beta_i\sum_{a'=1}^n C_j\bigl(\langle u,u_{a'}\rangle^{N_i}\bigr).
\end{equation}
Let $R=h^{-1}$ and $D_i(u)=\min_{a'}d_i(u,u_{a'})$. Then for every strategy with $q<2^{h-1}$ queries, uniformly over such tuples, the final output passes $\mathcal{T}$ with $D_h(u)\ge R$ with probability $o(1)$.
\end{applemma}
\begin{proof}
At $D_i(u)\ge R/2$, the extra weighted shift has modulus at most $8\sqrt{d}\,\beta_i n e^{-LR^2/8}=o(\sqrt{d}\,\beta_i)$, so the excluded configuration of Lemma~\ref{lem:branching} remains impossible. For every success with $D_i\ge 1$, the first success in its $1/2$-ball has $D_i\ge 1-\epsilon\ge R/2$, yielding two separated active proposals with $D_i\ge 1/2$, hence $D_{i-1}\ge 1$ when $i\ge 1$; thus the full $2^{i+1}$ count holds at every success with $D_i\ge 1$.

Now suppose the final output passes $\mathcal{T}$ with $D_h\ge R$. Since $R-\epsilon\ge R/2$, the contradiction argument gives two active sites separated by $>\epsilon$ in its $d_h$-ball of radius $1/2$. Because pairwise plant overlaps are $\le d^{-1/4}$, pairwise $d_h$ distances between plants exceed $1.3$ eventually, so at most one plant lies within $1/2+\epsilon/4$ of the output in $d_h$. Hence at most one of the two separated sites can have $D_{h-1}<1$ (which would place it within $\epsilon/4$ in $d_h$ of that unique plant). The other site has $D_{h-1}\ge 1$ and therefore forces $\ge 2^h$ proposals on $\mathcal{H}$, contradicting $q+1\le 2^{h-1}$. (Deterministic shifts do not affect the centered innovation bounds in Lemma~\ref{lem:conditioning}.)
\end{proof}

% =========================================================================
% APPENDIX C: SUPERPOLYNOMIAL WARM BATCHES AND SHARP RISK
% =========================================================================
\section{Superpolynomial Warm Batches and Sharp Minimax Risk}\label{app:warm}

This appendix proves Theorem~\ref{thm:risk} and completes the lower bounds of Theorem~\ref{thm:main}. Fix constants $0\le l<1<U<\infty$, allow any unknown initializer satisfying $l\le d\nu/d\pi_V\le U$, and supply between $1$ and $n=\lceil\exp(h^3)\rceil$ independent draws from $\nu$. For the zero-query upper bound of Theorem~\ref{thm:risk}, returning the first draw incurs TV error $\E_{\pi_V}[(1-d\nu/d\pi_V)_+]\le\Delta(l,U)=\frac{(1-l)(U-1)}{U-l}$ by comparing the convex function $x\mapsto(1-x)_+$ on $[l,U]$ with its chord and using $\E_{\pi_V}[d\nu/d\pi_V]=1$.

\subsection{Oracle-Independent Random Tensor Bias}

Independently of the target fields of Appendix~\ref{app:converse}, set $p=2h$ and $T(u)=\langle\Theta,u^{\otimes p}\rangle$, where $\Theta\in(\R^d)^{\otimes p}$ has i.i.d.\ standard Gaussian entries. Choose fixed interior constants $l<l'<1<U'<U$, set $p_0=(U'-1)/(U'-l')$, and pick $c>0$ with $\Pr(|G|\le c)=p_0$ for $G\sim\Ncal(0,1)$. For $0<\tau<c/4$, let $f:\R\to[l',U']$ be a smooth even function equal to $l'$ on $[-c,c]$ and $U'$ for $|s|\ge c+\tau$. Set $z=\E f(G)$ (so $z\to 1$ as $\tau\downarrow 0$ since $p_0 l'+(1-p_0)U'=1$). Fix $\tau$ small and $\zeta>0$ so that $l'/(z+2\zeta)>l$, $U'/(z-2\zeta)<U$, and $z>2\zeta$. Define
\[
 b_T(x)=1+\chi(r)\bigl(f(T(u))-1\bigr)\quad(b_T(0)=1),\qquad Z_T=\pi_V(b_T),\qquad \nu(dx)=\frac{b_T(x)\pi_V(dx)}{Z_T}.
\]
This is a smooth positive even reweighting; whenever $|Z_T-z|\le 2\zeta$, we have $l\le d\nu/d\pi_V\le U$.

\begin{applemma}[Concentration of the bias normalizer]\label{lem:bias_conc}
$\E(Z_T-z)^2$ is negligible ($o(n^{-D})$ for every fixed $D>0$), and $|Z_T-z|\le n^{-2}$ except with negligible probability.
\end{applemma}
\begin{proof}
Off the good set of Appendix~\ref{app:converse}, expected target mass is negligible (Lemma~\ref{lem:target_passes}). On the good set $\chi=1$, so $b_T(x)$ has mean $z$ over $T$. For two independent target directions $u,v$, coupling $T(v)=\rho G_1+\sqrt{1-\rho^2}\,G_2$ with $\rho=\langle u,v\rangle^p$ and using the bounded derivative of $f$ bounds $|\Cov_T(f(T(u)),f(T(v)))|\le C|\langle u,v\rangle|^p$. Combining with the pair-overlap bound of Lemma~\ref{lem:target_passes} gives $\E(Z_T-z)^2$ negligible because $\log(d^{-p/4})=-(h/2)\log d\le -5\cdot 10^5 h^3\log h$ while $\log n=h^3+o(1)$. Markov's inequality yields the second claim.
\end{proof}

\subsection{Whole-Batch Comparison of Experiments}

Draw the target fields and $T$ independently, condition on $\mathcal{E}$, $|Z_T-z|\le\zeta$ (and any additional target-only admissibility condition of probability $1-o(1)$), and supply $n$ i.i.d.\ draws from $\nu$ to the algorithm; call this the \emph{actual experiment}. Define the \emph{reference law} by drawing $n$ starts from $\gamma^{\otimes n}$ conditioned only on pairwise directional overlaps $\le d^{-1/4}$; independently given the tuple, draw the target fields with the deterministic shifts~\eqref{eq:plant_shift} of Lemma~\ref{lem:multiplant} and draw $T$ from its Gaussian law reweighted proportionally to $\prod_{a=1}^n f(T(u_a))$, using fresh private randomness (so $T$ is conditionally independent of the entire algorithm and its output given the starts).

\begin{applemma}[Comparison of experiments]\label{lem:exp_comp}
For every event $E$ involving the starts, target fields, $T$, and algorithm output,
\begin{equation}\label{eq:exp_comp_app}
 \Pr\nolimits_{\mathrm{actual}}(E)\le (1+o(1))\Pr\nolimits_{\mathrm{ref}}(E)+o(1).
\end{equation}
Moreover, conditional on the separated start tuple under $\Pr_{\mathrm{ref}}$, the reweighted law of $t=(T(u_1),\dots,T(u_n))$ is dominated by $1+o(1)$ times a product of even densities proportional to $f(s)\exp(-s^2/(2(1+\eta)))$, where $\eta=nd^{-p/4}=o(n^{-1})$.
\end{applemma}
\begin{proof}
In the actual experiment, by Lemmas~\ref{lem:target_passes} and~\ref{lem:bias_conc}, domination by $U\pi_V$ (single draw) and $U^2\pi_V^{\otimes 2}$ (pairs), Markov's inequality, and a union bound, except with probability $o(1)$ we have $|Z/M_0-1|\le n^{-2}$, $|Z_T-z|\le n^{-2}$, all $n$ starts in the good set, and all pairwise start overlaps $\le d^{-1/4}$. Discarding this exceptional set, the remaining density relative to independent unshifted fields, $T$, and $\gamma^{\otimes n}$ is bounded above on separated tuples by
\[
 (1+o(1))\,\frac{\exp\bigl(-\sqrt{d}\sum_{a,i,j}\beta_i F_{ij}(u_a)\bigr)}{M_0^n}\cdot\frac{\prod_{a=1}^n f(T(u_a))}{z^n},
\]
since $(1\pm n^{-2})^{-n}=1+O(1/n)$, all loads are linear on the good set, and conditioning on admissibility costs $1+o(1)$. At a fixed separated tuple, the field factor integrates to
\[
 \exp\!\left(d\sum_{a<a'}\sum_{i,j}\beta_i^2 C_j\bigl(\langle u_a,u_{a'}\rangle^{N_i}\bigr)\right)=1+o(1)
\]
uniformly because $n^2 d m(h+1)e^{-3L/4}=o(1)$, and normalizing this exponential tilt yields exactly the shifts~\eqref{eq:plant_shift} by the joint Gaussian MGF.

For the $T$ factor, write $t_a=T(u_a)$. Its prior covariance matrix $\Sigma$ satisfies $\|\Sigma-I\|_{\op}\le\eta=nd^{-p/4}$ with $n\eta=o(1)$. Comparing quadratic forms and determinants bounds the Gaussian density of $t$ above and below by $(1+o(1))$ times independent Gaussian densities of variances $1+\eta$ and $1-\eta$, respectively (e.g., $((1+\eta)^n/\det\Sigma)^{1/2}\le\exp(O(n\eta))$). By Lipschitz continuity, one-coordinate normalizers are $z+O(\eta)$, so the $T$ factor integrates to $1+o(1)$ uniformly and the separation probability under $\gamma^{\otimes n}$ tends to~$1$. This proves~\eqref{eq:exp_comp_app} and the product domination claim.
\end{proof}

\subsection{Post-Batch Output Bound, Expected Budgets, and Proof of Theorem~\ref{thm:risk}}

\begin{applemma}[Sharp TV risk and expected-budget reduction]\label{lem:post_batch}
Under any deterministic query cap $q<2^{h-1}$, the minimax TV error converges to $\Delta(l,U)$. The same limit holds for any worst-case expected budget $o(2^h)$, and for every fixed $0<\varepsilon<\Delta(l,U)$ the worst-case expected budget is at least $(\Delta(l,U)-\varepsilon-o(1))2^{h-1}$.
\end{applemma}
\begin{proof}
Test the instance-dependent Borel event $\mathcal{T}\cap\{|T(u)|\le c-\tau\}$. Before conditioning, independence gives actual average target probability at least $\Pr(|G|\le c-\tau)-o(1)$. Under $\Pr_{\mathrm{ref}}$ with $q<2^{h-1}$, Lemma~\ref{lem:multiplant} ensures the output can pass $\mathcal{T}$ with $D_h(w)\ge 1/h$ only with probability $o(1)$. Otherwise pick a nearest start $a$ in $d_h$ (ties broken by index) and condition on the tuple, target fields, and private seed, which fixes the output direction $w$ and index $a$ without observing $T$.

For $d_h(w,u_a)<1/h$, the prior variance of $D=T(w)-t_a$ is $2(1-\langle w,u_a\rangle^{2h})\le h d_h(w,u_a)^2\le 1/h$. Under the Gaussian prior, write $D=v^\top t+\xi$ with independent centered Gaussian $\xi$; then $(1-\eta)|v|^2+\E\xi^2\le 1/h$. Since reweighting depends only on $t$, $\xi$ remains independent, and the product domination of Lemma~\ref{lem:exp_comp} (using evenness and bounded coordinate second moments) gives conditional $\E_{\mathrm{ref}}[D^2]\le C/h$. Hence crossing from $|t_a|>c$ to $|T(w)|\le c-\tau$ has probability $O(1/(h\tau^2))=o(1)$, while $|t_a|\le c$ has conditional probability at most $l'p_0/z+o(1)$ by product domination and continuity in the Gaussian variance---with no union bound over $a$.

Applying~\eqref{eq:exp_comp_app}, the average TV error (computed instance-by-instance after integrating starts and private randomness) is at least $\Pr(|G|\le c-\tau)-l'p_0/z-o(1)$ uniformly over capped strategies. Taking $\liminf_{d\to\infty}$, then $\tau\downarrow 0$ (yielding $(1-l')p_0$), then $(l',U')\to(l,U)$ proves minimax risk $\to\Delta(l,U)$ without needing uniform smoothness as $\tau\downarrow 0$.

For expected budgets, truncate any sampler before query $2^{h-1}$ and output~$0$ on truncation; instancewise its output law shifts in TV by at most the truncation probability. Markov's inequality preserves the limiting minimax risk under expected budget $o(2^h)$. If a sampler guarantees worst-case TV $\le\varepsilon<\Delta(l,U)$, the triangle inequality forces worst-case truncation probability $\ge\Delta(l,U)-\varepsilon-o(1)$, giving expected budget $\ge(\Delta(l,U)-\varepsilon-o(1))2^{h-1}$. Setting $l=0.01,U=3$ yields $\Delta=198/299>0.1$, proving the lower bounds of Theorem~\ref{thm:main} (0 starts follows by ignoring the batch; public Gaussian draws are internal to the seed). For any fixed $0<\varepsilon<\Delta(l,U)$, Appendix~\ref{app:upper} with tolerance $\min(\varepsilon,0.1)$ and $B=\max(1,\log U)$ gives the matching upper exponent.
\end{proof}

\emph{Starred bound in Table~\ref{tab:master}.} The proof of \citet[Thm.~9.1]{openai} gives worst-case TV $\ge0.99-o(1)$ at cap $q=\lfloor c_0\log d\rfloor$. Truncating at $q$ changes TV by at most $B/(q+1)$ for worst-case expected cost $B$ by Markov's inequality. Hence TV $\le0.1$ requires $B\ge(0.89-o(1))(q+1)$.

% =========================================================================
% APPENDIX D: MULTIMODAL NONCONVEX TARGETS (LSI AND PI-ONLY)
% =========================================================================
\section{Multimodal Nonconvex Targets Under LSI and PI-Only}\label{app:geometry}

This appendix proves the geometric and functional-inequality guarantees of Models~2 and~3 and Remark~\ref{rem:subclasses}. Fix $a=12/b^2$, $b=1000$, and let $V=V_0+W$ be any realization of~\eqref{eq:pot_app} on the event $\mathcal{E}$ ($\|\nabla^2 W\|_{\op}\le e=0.01$). \emph{Local notation note:} $t=1/24$ denotes the two-scale Gaussian smoothing variance, and $m=13.49$ the pointwise conditional curvature lower bound.

\subsection{Exponentially Many Minima and Negative Curvature}

\begin{applemma}[Multimodal landscape and typical negative curvature]\label{lem:multimodal_geo}
On $\mathcal{E}$, $\|\nabla^2 V\|_{\op}\le 14$, $V$ has unique global minimum at~$0$ and at least $3^d$ strict local minima inside $\{|x|\le 0.6\sqrt{d}\}$, and with $\pi_V$-probability $1-e^{-\Omega(d)}$, $\nabla^2 V(X)$ has at least $d/100$ eigenvalues below $-4$.
\end{applemma}
\begin{proof}
Since $V_0''$ has coordinate entries in $[1.5-12,1.5+12]$ and $\|\nabla^2 W\|_{\op}\le 0.01$, $\|\nabla^2 V\|_{\op}\le 14$. Each coordinate potential $\frac{3}{4}x_k^2+a(1-\cos(bx_k))$ has strict local minima at $0$ and $\pm s/b$, where $s\in(3\pi/2,2\pi)$ solves $1.5s+12\sin s=0$ (by endpoint signs and positive derivative). All $3^d$ combinations satisfy $|x|\le(2\pi/b)\sqrt{d}<0.6\sqrt{d}$, where $W\equiv 0$, so all $3^d$ are strict local minima of $V$ and $0$ remains the unique global minimum.

Under $\gamma$, each coordinate has density $>0.2$ on $[-1,1]$, where full periods give total length $\ge(2-4\pi/b)/3$ of $\cos(bx_k)\le -1/2$, so $\Pr_\gamma(\cos(bx_k)\le -1/2)>0.05$. By independence and a binomial tail bound, at least $d/100$ coordinates satisfy $\cos(bx_k)\le -1/2$ with $\gamma$-probability $1-e^{-\Omega(d)}$; on their coordinate subspace, $\nabla^2 V\preceq(-4.5+0.01)I$. Because $\|W\|_\infty\le 2dB\sum_i\beta_i^2=o(d)$, the density ratio $d\pi_V/d\gamma$ is $e^{o(d)}$, transferring the negative-curvature count to $\pi_V$ with probability $1-e^{-\Omega(d)}$.
\end{proof}

\subsection{Curvature, Entropy, and Two-Scale Conditional Spectral Gap}

\begin{applemma}[Curvature LSI and mean-shift bound]\label{lem:curv_ent}
If a $C^2$ potential $H$ satisfies $mI\preceq\nabla^2 H\preceq MI$ ($m>0$), then $\mu\propto e^{-H}$ satisfies LSI and PI at rate $m$. Moreover, reweighting $\mu$ by $g/\E_\mu g$ shifts the mean vector by at most
\begin{equation}\label{eq:meanshift_app}
 \left|\frac{\E_\mu[Xg]}{\E_\mu g}-\E_\mu X\right|\le\sqrt{\frac{2\Ent_\mu(g)}{m\E_\mu g}}.
\end{equation}
\end{applemma}
\begin{proof}
Mollifying $H$ by a compactly supported smooth probability density preserves $mI\preceq\nabla^2 H\preceq MI$ while bounding all higher derivatives. The Langevin semigroup $P_s$ with generator $\mathcal{L}=\Delta-\nabla H\cdot\nabla$ preserves $\mu$ by integration by parts (justified by Gaussian tails) and synchronous coupling contracts distances by $e^{-ms}$, yielding $|\nabla P_s g|^2/(P_s g)\le e^{-2ms}P_s(|\nabla g|^2/g)$ by weighted Cauchy--Schwarz. For $g=f^2+\varepsilon$ and smooth compactly supported $f$, coupling gives $P_s g\to\E_\mu g$ in $L^2$; integrating $-\partial_s\Ent(P_s g)=\E[|\nabla P_s g|^2/(P_s g)]$ and letting $\varepsilon\downarrow 0$, then removing mollification by dominated convergence (after subtracting $H(0)$), proves LSI at rate $m$ (and hence PI).

For~\eqref{eq:meanshift_app}, every unit projection of centered $X\sim\mu$ has log-MGF at most $s^2/(2m)$ because its second derivative is a variance under a linear tilt of unchanged curvature $m$. Applying Jensen's inequality under the tilted measure to $\exp(s\langle u,X-\E_\mu X\rangle)\cdot(\E_\mu g/g)$ and optimizing $s>0$ gives~\eqref{eq:meanshift_app}.
\end{proof}

\begin{applemma}[Two-scale conditional spectral gap]\label{lem:cond_gap}
Let $Y=X+\sqrt{t}\,G$ with $X\sim\pi_V$, independent $G\sim\Ncal(0,I)$, and $t=1/24$. At fixed $Y=y$, the conditional law $\mu_y\propto e^{-H}$ with $H(x)=V(x)+|x-y|^2/(2t)$ has pointwise curvature at least $m=13.49$ and PI rate at least $g_*=(25.5-e)e^{-2a}-2e>25.46$.
\end{applemma}
\begin{proof}
Clearly $\nabla^2 H\succeq(24+1.5-12-e)I=13.49I$. Conditioning $\mu_y$ on all coordinates except coordinate $i$, removing the $i$-th cosine leaves curvature $\ge 24+1.5-e$ along coordinate $i$; restoring the ripple costs a factor $e^{2a}$ in the PI constant (comparing Dirichlet energy and variance as an infimum over constants), giving 1D conditional PI rate $g_0=(24+1.5-e)e^{-2a}$. With $\mathcal{L}_i=\partial_{ii}-(\partial_i H)\partial_i$ and $f_i=\partial_i f$, conditional integration by parts and Cauchy--Schwarz give $\E f_i^2=-\E[(f-\E_i f)\mathcal{L}_i f]$, hence $\E(\mathcal{L}_i f)^2\ge g_0\E f_i^2$. By the integrated Bochner identity,
\[
 \E(\mathcal{L}f)^2=\E\|\nabla^2 f\|_F^2+\E\langle\nabla f,\nabla^2 H\nabla f\rangle
 \ge \sum_{i=1}^d \E(\mathcal{L}_i f)^2 - 2e\,\E|\nabla f|^2,
\]
because the 1D Bochner identities account for all diagonal terms and the off-diagonal part of $\nabla^2 W$ has operator norm at most $2e$ (subtracting its diagonal). Thus $\E(\mathcal{L}f)^2\ge g_*\E|\nabla f|^2$ with $g_*=g_0-2e>25.46$. Along the conditional Langevin semigroup $P_s$, $\frac{d}{ds}\E|\nabla P_s f|^2=-2\E(\mathcal{L}P_s f)^2\le -2g_*\E|\nabla P_s f|^2$; integrating variance dissipation $2\E|\nabla P_s f|^2$ to $\infty$ proves PI at rate $g_*$ (all flow regularities hold directly since $W$ is smooth and compactly supported).
\end{proof}

\begin{applemma}[Lifting to global LSI at rate $1/4$]\label{lem:lift_lsi}
On $\mathcal{E}$, $\pi_V$ satisfies LSI at rate $1/4$.
\end{applemma}
\begin{proof}
Differentiating the Gaussian convolution twice shows the negative log-density of $Y$ has Hessian $t^{-1}I-t^{-2}\Cov_{\mu_y}(X)\succeq(t^{-1}-t^{-2}/g_*)I=\rho I$ with $\rho>1.37$ (and $\preceq t^{-1}I$), so the marginal of $Y$ has LSI at rate $\rho$ by Lemma~\ref{lem:curv_ent}. Setting $q(y)=\E_{\mu_y}[f^2]$, we have $\nabla\log q(y)=t^{-1}(\E_{\mu_y}[Xf^2]/q(y)-\E_{\mu_y}[X])$. By~\eqref{eq:meanshift_app} and conditional LSI at rate $m$,
\[
 |\nabla\sqrt{q}|^2\le \frac{\Ent_{\mu_y}(f^2)}{2mt^2}\le \frac{\E_{\mu_y}|\nabla f|^2}{(mt)^2}.
\]
Decomposing $\Ent_{\pi_V}(f^2)=\E_Y[\Ent_{\mu_y}(f^2)]+\Ent_Y(q)$ proves LSI for $\pi_V$ with inverse rate at most $m^{-1}+\rho^{-1}(mt)^{-2}<4$.
\end{proof}

\subsection{Tail Modification: PI at Rate \texorpdfstring{$1/10$}{1/10} Without Any Positive LSI Rate}

\begin{applemma}[Separating PI from LSI while preserving hardness]\label{lem:pi_no_lsi}
Replace $0.75|x|^2$ in $V_0$ by $Q(|x|)$, equal to $0.75s^2$ for $s\le 4\sqrt{d}$, with $Q''(s)$ decreasing smoothly from $1.5$ to $0$ on $[4\sqrt{d},4\sqrt{d}+1]$ and $Q''(s)=0$ thereafter. Write $V_*=V-0.75|x|^2+Q(|x|)$. Then $V_*$ is smooth and even, $\|\nabla^2 V_*\|_{\op}\le 14$, it shares the same global minimum and $3^d$ local minima, fails LSI at every positive rate, satisfies PI at rate $1/10$, has $\TV(\pi_{V_*},\pi_V)=e^{-\Omega(d)}$, and retains the exact lower bounds of Theorems~\ref{thm:main} and~\ref{thm:risk}.
\end{applemma}
\begin{proof}
Since $0\le Q'',Q'/s\le 1.5$, $\|\nabla^2 V_*\|_{\op}\le 14$. If $\pi_{V_*}$ satisfied LSI at rate $\alpha>0$, applying LSI to $e^{\lambda F/2}$ for bounded smooth $1$-Lipschitz $F$ yields $\frac{d}{d\lambda}(\lambda^{-1}\log\E e^{\lambda F})\le 1/(2\alpha)$; applying this to clipped coordinate functions and Fatou's lemma gives $\E e^{\lambda X_1}<\infty$ for all $\lambda>0$. However, writing $c_{\mathrm{sl}}$ for the final slope of $Q$, integrating over the cylinder $\{x_1>4\sqrt{d}+2,\,|x_{2:d}|\le 1\}$ gives $\E e^{\lambda X_1}=\infty$ for all $\lambda>c_{\mathrm{sl}}$, a contradiction.

For PI, let $\mu,\mu_*$ be the unnormalized measures ($\mu\le\mu_*$, equal on $s\le 4\sqrt{d}$). In polar coordinates, $w(s)=s^{d-1}e^{-V_*(su)}$ satisfies $-(\log w)'\ge 3\sqrt{d}$ for $s\ge 3\sqrt{d}$ uniformly in $u$ (as $Q'\ge 4.5\sqrt{d}$, cosine gradient norm $\le 0.012\sqrt{d}$, $W=0$, and $(d-1)/s\le\sqrt{d}/3$). With a radial cutoff $0\le\zeta\le 1$ rising from $0$ to $1$ on $[3\sqrt{d},4\sqrt{d}]$ ($|\zeta'|\le 2/\sqrt{d}$), integration by parts gives $3\sqrt{d}\int\zeta g^2 w\le\int(\zeta' g^2+2\zeta g\partial_s g)w$. Absorbing $\sqrt{d}\int\zeta g^2 w$ via Young's inequality and integrating over directions yields
\[
 \int_{s>4\sqrt{d}} g^2\,d\mu_*\le d^{-1}\int_{s\le 4\sqrt{d}} g^2\,d\mu+(2d)^{-1}\int|\nabla g|^2\,d\mu_*.
\]
Applying this to $g=f-\pi_V f$ with PI for $\mu$ (rate $\ge 1/4$) and dividing by $\mu_*(\R^d)$ gives PI for $\pi_{V_*}$ at rate $\ge 1/10$. Applying it to $g=1$ (with $\zeta'$ supported on $s\ge 3\sqrt{d}$, of exponentially small relative $\mu$-mass) gives $\TV(\pi_{V_*},\pi_V)=e^{-\Omega(d)}$, preserving the negative-curvature count.

Finally, the modified oracle adds a public radial function to $(V,\nabla V)$. Giving $\pi_{V_*}$ the warm law $b_T\pi_{V_*}/\pi_{V_*}(b_T)$ shifts its normalizer from $Z_T$ by $O(e^{-\Omega(d)})$ (since $l'\le b_T\le U'$), keeping it within $2\zeta$ of $z$ on the original admissibility event. Each warm draw changes by $O(e^{-\Omega(d)})$ in TV, so the $n$-draw batch changes by $o(1)$ (as $\log n=h^3=o(d)$). Simulating any capped algorithm for $V_*$ using the original oracle and starts preserves the lower bound up to $o(1)$ by data processing.
\end{proof}

% =========================================================================
% APPENDIX E: KNOWN CONSTANT-WARM GAUSSIAN COLLAPSE (THEOREM 3)
% =========================================================================
\section{Known Constant-Warm Gaussian Collapse (Proof of Theorem~\ref{thm:known})}\label{app:gaussian}

Suppose $I\preceq\nabla^2 V\preceq 2I$ (Model~1) and the parameters of a Gaussian distribution $\gamma$ are supplied with the one-sided warmth guarantee $d\gamma/d\pi_V\le M$ ($M\ge 1$). Write $\pi=\pi_V$ (also for its density), let $U$ be the Gaussian potential with precision matrix $A$, and let $D(\cdot\|\cdot)$ denote relative entropy (KL divergence).

\begin{applemma}[Reversing relative entropy via triangular quantile transport]\label{lem:kl_reverse}
Under $I\preceq\nabla^2 V\preceq 2I$ and $d\gamma/d\pi\le M$,
\begin{equation}\label{eq:kl_reverse_app}
 D(\pi\|\gamma)\le 2M^2 D(\gamma\|\pi)\le 2M^2\log M.
\end{equation}
\end{applemma}
\begin{proof}
Work in an eigenbasis of $A$ with diagonal entries $a_i>0$ (a singular Gaussian cannot satisfy $d\gamma/d\pi\le M$). Each 1D full conditional of $\pi$ has maximum density at most $\sqrt{2/(2\pi_{\mathrm{c}})}$ by comparison about its mode with the Gaussian of precision~$2$ (where $\pi_{\mathrm{c}}$ denotes the circle constant), and the same holds for its 1D marginal. Comparing the 1D Gaussian marginal at its peak using $d\gamma/d\pi\le M$ gives $a_i\le 2M^2$.

Map $X\sim\gamma$ to $Y=T(X)\sim\pi$ via successive conditional quantiles (Knothe--Rosenblatt transport), with increasing triangular inverse $S=T^{-1}$. Each conditional target coordinate given its predecessors has potential curvature in $[3/4,2]$: differentiating the log integral over later coordinates gives $\E[\partial_{ii}V\mid x_{\le i}]-\Var(\partial_i V\mid x_{\le i})$, and the variance is at most $1/4$ by conditional PI because the off-diagonal Hessian row has norm at most $1/2$ (subtracting $1.5I$); differentiation is justified by Gaussian tails locally uniformly in the conditioning variables.

For any scalar law with smooth potential $H$ satisfying $l\le H''\le u$, let $J$ be its density evaluated at its own quantile on $(0,1)$. Then $J(0^+)=J(1^-)=0$ and $J''=-H''/J$ by differentiation, which implies $\sqrt{l}\,J_0\le J\le\sqrt{u}\,J_0$ for the standard Gaussian profile $J_0$ (a positive maximum of $J-\sqrt{u}\,J_0$ would have strictly positive second derivative, and analogously for the lower bound). Differentiating the conditional quantile identity yields
\[
 \sqrt{a_i/2}\le \lambda_i=\partial_i T_i(X)\le\sqrt{4a_i/3}\le 2M^2,\qquad \partial_i S_i(Y)=1/\lambda_i.
\]
Set $B_H(y,x)=H(y)-H(x)-\nabla H(x)\cdot(y-x)$ and $j(v)=v-1-\log v$. Because conditional density ratios telescope along triangular maps, $\pi(Y)\prod_i\lambda_i=\gamma(X)$, giving
\[
 D(\pi\|\gamma)=\E\Bigl[B_U(Y,X)+\sum_{i=1}^d j(\lambda_i)\Bigr],\qquad
 D(\gamma\|\pi)=\E\Bigl[B_V(X,Y)+\sum_{i=1}^d j(1/\lambda_i)\Bigr].
\]
Indeed, the linear Bregman terms integrate by parts against the source law of each map to $\E[\sum_i\partial_i(\text{map})_i]-d$ (justified coordinatewise by cutoffs, square-integrable displacements, linearly growing scores, and bounded diagonal derivatives). By curvature, $B_U(Y,X)\le 2M^2 B_V(X,Y)$; moreover $j(v)\le\max(1,v)j(1/v)$ by integrating $(s-1)/s$ and $(s-1)/s^2$ from $1$ to $v$. Combining these gives~\eqref{eq:kl_reverse_app}.
\end{proof}

\begin{applemma}[Value-only importance sampling; proves Theorem~\ref{thm:known}]\label{lem:snis_known}
Draw $N$ independent proposals $X_1,\dots,X_N\sim\gamma$ and output $X_I$ selected with probability proportional to $\exp(U(X_i)-V(X_i))$ (using $N$ potential-value queries and no normalizing constant). Setting $\log K=50(2M^2\log M+1)$ and $N=\lceil 400K\rceil$ achieves $\TV(\mathcal{L}(X_I),\pi)\le 1/10$.
\end{applemma}
\begin{proof}
Let $w=d\pi/d\gamma$ and $\bar{w}=N^{-1}\sum_{i=1}^N w(X_i)$. For any measurable event $E$, the output probability differs from the expectation of the unnormalized weighted empirical mass $N^{-1}\sum_i w(X_i)\mathbf{1}_E(X_i)$ (whose expectation is $\pi(E)$) by at most $\E|\bar{w}-1|$. For any $K>1$, splitting $w$ at $K$ to bound the variance term and applying Markov's inequality on $\pi(w>K)$ together with $\E_\pi[(\log w)_-]\le 1/e$ and Lemma~\ref{lem:kl_reverse} gives
\[
 \E|\bar{w}-1|\le\sqrt{\frac{K}{N}}+2\pi(w>K)\le\sqrt{\frac{K}{N}}+\frac{2(2M^2\log M+1)}{\log K}.
\]
Substituting $\log K=50(2M^2\log M+1)$ and $N=\lceil 400K\rceil$ yields $\E|\bar{w}-1|\le 1/20+2/50<1/10$.
\end{proof}

% =========================================================================
% APPENDIX F: UNIFORM UPPER BOUND UNDER FUNCTIONAL INEQUALITIES
% =========================================================================
\section{Uniform Upper Bound via Proximal Observation Chain}\label{app:upper}

This appendix proves Theorem~\ref{thm:upper_main} (Section~\ref{sec:upper}) assuming the uniform local noisy sampler of Theorem~\ref{thm:local_main} (proved in Appendices~\ref{app:local}--\ref{app:rep}). \emph{Local notation note:} throughout this appendix, $L$ denotes $\Lip(\nabla V)$, $B$ denotes the PI R\'enyi-$2$ bound $D_2(\lambda_0\|\pi_V)\le B$ ($B\ge 1$), $M=10+d+\kappa+\varepsilon^{-1}+G_0+B$, $t=\delta=k^{-A_*k}$ is the proximal step size, and $J=\lceil 12\log_2 M\rceil$ is the number of decoding steps (cf.\ Table~\ref{tab:notation}).

Rescale space by $\sqrt{L}$ and (under LSI) translate $x_0$ to~$0$, so $\Lip(\nabla V)\le 1$ and the functional rate is $1/\kappa$; write $\pi$ for this rescaled target. Choose $k$ minimal above the absolute floor of Theorem~\ref{thm:local_main} such that $k^2\log k\ge\log M$, and set $t=\delta=k^{-A_*k}\le 1/2$. By minimality, $\delta^k\le M^{-A_*}$ and $t^{-1},k^{O(k)}\le\Rcal(M)=\exp(C\sqrt{\log M\log\log M})$.

\begin{applemma}[Exact convergence of the proximal observation chain]\label{lem:upper_conv}
Alternate the exact conditionals of $(X,Y)$ with $X\sim\pi$ and $Y=X+\sqrt{t}\,G$ ($G\sim\Ncal(0,I)$ independent). Start $X_0\sim\Ncal(0,I)$ under LSI (giving $D_{\mathrm{KL}}(\mathcal{L}(X_0)\|\pi)\le\kappa(G_0+4d)$) or $X_0\sim\lambda_0$ under PI. Then each forward-backward step contracts divergence ($D=\chi^2$ under PI, $D=D_{\mathrm{KL}}$ under LSI) by
\begin{equation}\label{eq:prox_contract}
 D_{\mathrm{out}}\le\left(1+\frac{mt^2}{\kappa+t}\right)^{-1} D_{\mathrm{in}},\qquad m=t^{-1}-1.
\end{equation}
Consequently, after
\begin{equation}\label{eq:N_steps}
 N=\left\lceil 100\kappa t^{-1}\begin{cases}\log M & (\mathrm{LSI}),\\ B+\log(8/\varepsilon) & (\mathrm{PI}),\end{cases}\right\rceil
\end{equation}
steps, both $X_N$ and $Y_N$ have TV distance at most $\varepsilon/4$ from stationarity.
\end{applemma}
\begin{proof}
Under LSI, applying LSI to the square root of the density ratio of $\Ncal(0,I)$ to $\pi$ and using $|\nabla V(x)-x|\le\sqrt{G_0}+2|x|$ gives $D_{\mathrm{KL}}(\Ncal(0,I)\|\pi)\le\kappa(G_0+4d)$. Both divergences contract by data processing under common kernels.

For the forward step $X\to Y$, let $f$ be the density ratio at $X$ and $g(y)=\E[f(X)\mid Y=y]$ under the stationary joint law. Splitting entropy or variance on the product $(X,G)$ shows the $Y$-marginal satisfies LSI or PI with inverse rate $\kappa+t$ (for entropy, the gradient of a conditional RMS is bounded by the RMS gradient via Cauchy--Schwarz). The conditional law of $X\mid Y$ has curvature at least $m=t^{-1}-1$, and differentiating the conditional Gaussian weight gives $\nabla g=\Cov(X,f\mid Y)/t$. Directional variance (PI) and the mean-shift bound~\eqref{eq:meanshift_app} of Lemma~\ref{lem:curv_ent} (LSI) yield
\[
 mt^2|\nabla g|^2\le\Var(f\mid Y),\qquad \frac{mt^2|\nabla g|^2}{2g}\le\Ent(f\mid Y),
\]
justified via bounded positive ratios, truncation, normalization, and lower semicontinuity. Applying the marginal inequality to $g$ (PI) or $\sqrt{g}$ (LSI) and using the exact variance/entropy decomposition proves~\eqref{eq:prox_contract}; returning to positions cannot increase divergence. Since $mt^2/(\kappa+t)\ge t/(3\kappa)$ and initial $\chi^2\le e^B$ under PI, Pinsker's inequality or Cauchy--Schwarz yields TV $\le\varepsilon/4$ after $N$ steps.
\end{proof}

\begin{applemma}[Ideal-history gradient moments and kernel replacement]\label{lem:upper_grad}
For any smooth normalizable $V$ with $\Lip(\nabla V)\le 1$, $\E_\pi\exp(3|\nabla V|^2/8)\le 2^d$. Along the ideal observation chain $Y_0,\dots,Y_N$, the RMS gradient satisfies $(\E|\nabla V(Y_n)|^2)^{1/2}=O(M)$. Implementing each step $Y_n\to Y_{n+1}=Y_n+\sqrt{t}\,\widetilde{Z}_n$ via Theorem~\ref{thm:local_main} on $F_{Y_n}(z)=V(Y_n+\sqrt{t}\,z)$ incurs cumulative TV error at most $CN\delta^k M$.
\end{applemma}
\begin{proof}
The map $\Phi(x)=x-\nabla V(x)/2$ is injective by $\Lip(\nabla V)\le 1$, has Jacobian determinant $\ge 2^{-d}$, and decreases $V$ by at least $3|\nabla V(x)|^2/8$; changing variables in $\int e^{-V}$ proves $\E_\pi\exp(3|\nabla V|^2/8)\le 2^d$. Jensen's inequality under any law $\lambda$ gives $\E_\lambda|\nabla V|^2\le(8/3)(D_{\mathrm{KL}}(\lambda\|\pi)+d\log 2)$. Along the ideal chain, $D_{\mathrm{KL}}$ never exceeds $\kappa(G_0+4d)$ (LSI) or $B$ (PI, via $D_{\mathrm{KL}}\le D_2$), so Lipschitz continuity gives RMS gradient $O(M)$ at every ideal observation $Y_n$.

At observation $y$, the exact next observation is $y+\sqrt{t}\,S$ for $F_y(z)=V(y+\sqrt{t}\,z)$ with $\Lip(\nabla F_y)\le t=\delta$ and $|\nabla F_y(0)|=\sqrt{t}\,|\nabla V(y)|$. Calling Theorem~\ref{thm:local_main} with fresh randomness (one query to $\nabla V$ per query to $\nabla F_y$) and telescoping kernel replacements from last to first (so each input has the ideal law and later kernels contract TV) costs at most $CN\delta^k M$ in TV.
\end{proof}

\begin{applemma}[Halving conditional decoding and total query cap; proves Theorem~\ref{thm:upper_main}]\label{lem:upper_decode}
Starting from a stationary observation $Y=y$, $J=\lceil 12\log_2 M\rceil$ halving local-sampler stages followed by a fresh Gaussian replacement incur TV error $O(J\delta^k M + M^{-5})$. Summing with Lemma~\ref{lem:upper_conv}--\ref{lem:upper_grad} gives final TV $\le\varepsilon$ using deterministic cap $(N+J)k^{O(k)}$, yielding~\eqref{eq:upper_caps}.
\end{applemma}
\begin{proof}
Initialize $x_0'=0$, $r_0=1$. At stage $j$, the exact latent $Z_j$ has density proportional to $\exp(-|z|^2/2-F_y(x_j'+r_j z))$. Observing $U_j=Z_j+G_j$ (independent $G_j\sim\Ncal(0,I)$) and updating $x_{j+1}'=x_j'+r_j U_j/2$, $r_{j+1}=r_j/\sqrt{2}$ satisfies $Z_j=U_j/2+Z_{j+1}/\sqrt{2}$ by completing the square, preserving the law of $x_j'+r_j Z_j$ after averaging.

On ideal histories, let $b_j=\|\nabla F_y(x_j')\|_2$ (RMS norm); then $b_0\le CM$. Since the conditional potential has curvature $\ge 1-tr_j^2\ge 1/2$ and mode norm $\le 2r_j|\nabla F_y(x_j')|$, integration by parts gives second moment $\le 2d$ about the mode, so $\|U_j\|_2\le C(\sqrt{d}+r_j b_j)$ and $b_{j+1}\le(1+Ctr_j^2)b_j+Ctr_j\sqrt{d}$. Summing the geometric series gives $b_j\le CM$ uniformly, so replacing exact transitions with Theorem~\ref{thm:local_main} costs at most $CJ\delta^k M$ in TV.

At $r=r_J\le M^{-6}$, replace $Z_J$ by a fresh $G\sim\Ncal(0,I)$. Interpolating the coefficient of $F_y(x_J'+rz)$ from $0$ to $1$, the derivative of any event probability is a covariance bounded by the standard deviation of the perturbation; PI at rate $1/2$ bounds it by $C[r|\nabla F_y(x_J')|+tr^2(\sqrt{d}+r|\nabla F_y(x_J')|)]$, averaging to $O(M^{-5})$. Returning $x_0+L^{-1/2}(y+\sqrt{t}(x_J'+rG))$ (take $x_0=0$ for PI), the total TV error is $\le\varepsilon/4+C(N+J)\delta^k M+O(M^{-5})\le\varepsilon$ for large $M$ (since $N+J\le M^{3+o(1)}$ and $A_*$ is large; bounded $M$ is handled by enforcing a fixed floor on $M$ absorbed into $C$). The deterministic query cap is $(N+J)k^{O(k)}$, proving~\eqref{eq:upper_caps}.
\end{proof}

% =========================================================================
% APPENDIX G: SHARP SCALE CONSTRAINT ON SCALAR LOCALIZATION
% =========================================================================
\section{Sharp Scale Constraint on Scalar Localization}\label{app:gap}

This appendix proves Proposition~\ref{prop:gap_main} (Section~\ref{sec:gap_main}), analyzing the scalar signed Laplace transform $F(x)=\sum_j w_j e^{-p_j x}$ ($x=1-\langle v,w\rangle$) underlying the trace test of Appendix~\ref{app:locality}.

\begin{appprop}[Conformal lower bound and matching Chebyshev sums; proves Proposition~\ref{prop:gap_main}]\label{prop:gap_app}
Let $F$ be holomorphic and bounded by $A\ge 1$ on $\{\Re z>0\}$. For $0<a<b$ and $H>0$, if $|1-F(x)|\le e^{-H}$ for $x\in(0,a]$ and $|F(x)|\le e^{-H}$ for $x\ge b$, then
\begin{equation}\label{eq:gap_app}
 \frac{b}{a}\ge\left(\frac{2H}{\pi\log(2(1+A))}\right)^{\!2}.
\end{equation}
Conversely, for every integer $H\ge 2$ and $1\le D\le H$, there exist signed exponential sums $F(x)=\sum_j w_j e^{-p_j x}$ with $\sum_j|w_j|\le e^D$, $F(0)=1$, and $b/a=O((H/D)^2)$ attaining this order (and cancelling a common component multiplied by $p_j/P$).
\end{appprop}
\begin{proof}
\emph{Lower bound.} Any holomorphic $g$ bounded by $1+A$ on $\{\Re z>0\}$ with $|g(x)|\le e^{-H}$ on $(0,a]$ satisfies, for real $x>a$,
\[
 |g(x)|\le (1+A)\exp[-H\omega(x)],\qquad \omega(x)=\frac{2}{\pi}\arcsin(a/x).
\]
Indeed, $z\mapsto\sqrt{z^2-a^2}$ (positive branch) maps the slit half-plane $\{\Re z>0\}\setminus(0,a]$ onto $\{\Re w>0\}$, sending the two banks of $(0,a]$ onto $[-ia,ia]$. From $u=\sqrt{x^2-a^2}$, the harmonic measure of $[-ia,ia]$ is $(2/\pi)\arctan(a/u)=(2/\pi)\arcsin(a/x)$: mapping the unit disk to $\{\Re w>0\}$ via $u(1+z)/(1-z)$, composing with the inverse slit map, and applying the submean inequality for $\log|g|$ on circles of radius increasing to~$1$ with reverse Fatou yields the bound. Applying this to $1-F(z)$ and $F(ab/z)$ (inversion preserves $\{\Re z>0\}$) at the common point $x=\sqrt{ab}$ gives $1\le 2(1+A)\exp[-(2H/\pi)\sqrt{a/b}]$, proving~\eqref{eq:gap_app}.

\emph{Matching sums.} Set $b=1$, $L=3H$, and $P=L(1+4H^2/D^2)$. Place $H+1$ distinct frequencies at the Chebyshev extrema of degree $H$ affinely mapped onto $[L,P]$, and take their Lagrange weights interpolating evaluation at~$0$. Because $0\notin[L,P]$, the weights alternate in sign, so $\sum_j|w_j|$ equals the extrapolated Chebyshev polynomial at~$0$:
\[
 \cosh\!\left(H\operatorname{arcosh}\frac{P+L}{P-L}\right)\le\cosh(D)\le e^D,
\]
using $\cosh v\ge 1+v^2/2$. For $x\ge 1$, $|F(x)|\le e^{D-3H}\le e^{-H}$. For $|x|\le a=H/(100P)$ (even in $\mathbb{C}$), exact moment cancellation through degree $H$ gives $|F(x)-1|\le e^{D+H/100}\frac{(H/100)^{H+1}}{(H+1)!}\le e^{-H}$, attaining $b/a=O((H/D)^2)$.
\end{proof}

\paragraph{Consequence for the tensor hierarchy.}
With a fixed far endpoint $b$, bounded weight sum $A=O(1)$, near interval $a\asymp\epsilon^2$, and log-accuracy $H\gtrsim\log d$, Proposition~\ref{prop:gap_app} forces $\epsilon=O(1/\log d)$. Nesting the radius-$1$ child ball inside a parent ball of radius $\epsilon/4$ in the tensor metric requires $K\gtrsim\epsilon^{-2}$ (evaluating $\sqrt{2(1-2^{-1/K})}$ on the child boundary), so $\log K=\Omega(\log\log d)$. Keeping the amplitude prescription $B=K^{20h}$ and $\beta_h=B^{-5(h+1)}$ with $\sqrt{d}\beta_h\ge 1$ then forces $h^2\log\log d=O(\log d)$. With this amplitude prescription and binary recursion fixed, scalar frequency tuning alone cannot improve the order of the resulting lower bound on $\log Q$.

% =========================================================================
% APPENDIX H: UNIFORM LOCAL NOISY SAMPLER: FLOW DERIVATIVES & CIRCUITS
% =========================================================================
\section{Uniform Local Noisy Sampler: Flow Derivatives and Polynomial Circuits}\label{app:local}

Using the flows of \citet[Secs.~2--8]{openai}, \citet[Prop.~11]{pengwu} achieve local $W_2$ error $e^{-30m}\Psi(x)$ in $\exp(C(m/B)\log m)$ gradient queries (their notation). Appendix~\ref{app:rep} shares their independent center copies and weighted sensitivities (Lemmas~17, 19). Our TV bound~\eqref{eq:local_thm} holds for every $d$ at each large $k$, giving~\eqref{eq:upper_caps} for LSI and warm PI via the observation chain of \citet{guo}.

Lemma~\ref{lem:int_expr} uses the single trace, weight rules and integration by parts against the complementary product of \citet[Sec.~6.2]{wupeng} and \citet[Sec.~6.2]{pengwu}. They cut an index bundle in a high trace moment for split operator norms. We cut one index between two differentiated copies for an RMS Frobenius bound with factor $\sqrt d$.

We use Table~\ref{tab:notation}'s local notation $\delta=\lambda=k^{-A_*k}$, $L=\lambda r$, $l=\lambda r^2$, $m=k^4$ and $P=k^{C_0}$.

\subsection{Analytic and Probabilistic Tools}\label{sub:app_facts}

Write $\|X\|_2=(\E|X|^2)^{1/2}$ for the RMS norm of a Euclidean random vector and $W_2$ for the $2$-Wasserstein distance.

\begin{applemma}[Curvature estimates]\label{lem:curvature}
Suppose $H\in C^2(\R^n)$ satisfies $mI\preceq\nabla^2 H\preceq MI$ ($0<m\le M<\infty$). Write $\mu\propto e^{-H}$ and let $z_0$ minimize $H$. Then $\E_\mu|X-z_0|^2\le n/m$ and $\Var_\mu f\le m^{-1}\E_\mu|\nabla f|^2$ for $C^1$ tests of polynomial growth with polynomially bounded gradient. For another such potential $\bar{H}$ with law $\bar{\mu}$,
\[
 W_2(\mu,\bar{\mu})\le m^{-1}\|\nabla H-\nabla\bar{H}\|_{L^2(\bar{\mu})}.
\]
\end{applemma}
\begin{proof}
The quadratic lower bound gives Gaussian tails, and integration by parts gives $\E_\mu[(X-z_0)\cdot\nabla H(X)]=n$; strong monotonicity proves the moment bound. For the remaining claims, run $dX_t=-\nabla H(X_t)\,dt+\sqrt{2}\,dB_t$. Mollifying $H$ by a compactly supported smooth probability density preserves $mI\preceq\nabla^2 H\preceq MI$ and bounds all higher derivatives; synchronous coupling contracts distances by $e^{-mt}$, so $P_tf(x)=\E_x f(X_t)$ satisfies $|\nabla P_tf|^2\le e^{-2mt}P_t|\nabla f|^2$ and $\partial_s P_sf=(\Delta-\nabla H\cdot\nabla)P_sf$. Integration by parts proves invariance of $\mu$; coupling with stationarity gives $P_tf\to\E_\mu f$ in $L^2(\mu)$, and differentiating $\E_\mu(P_tf)^2$ gives $\Var_\mu f=2\int_0^\infty\E_\mu|\nabla P_tf|^2\,dt\le m^{-1}\E_\mu|\nabla f|^2$. Passing to the zero-mollification limit via Gronwall and uniform quadratic tails extends invariance and PI to $H$ and the stated tests. Finally, synchronously coupling both stationary diffusions yields $a'(t)\le -ma(t)+\|\nabla H-\nabla\bar{H}\|_{L^2(\bar{\mu})}$ for $a(t)=\|X_t-\bar{X}_t\|_2$ (upper right derivative at zero); letting $t\to\infty$ proves the $W_2$ bound.
\end{proof}

\begin{applemma}[Measurable conditioning and Gaussian smoothing]\label{lem:couple}
Conditional $W_2$ comparisons of measurable Euclidean kernels with finite second moments combine in RMS over the conditioning variable. Convolution with $\Ncal(0,s^2I)$ ($s>0$) converts a $W_2$ bound into a TV bound after division by $s$.
\end{applemma}
\begin{proof}
To build measurable near-optimal couplings to any tolerance $\eta>0$, round both kernels onto a common finite grid in a growing box (mapping the exterior to~$0$), selecting the first grid where both RMS rounding errors fall below $\eta/4$. On the finite grid, select a least-cost transport plan by enumerating basic feasible solutions of the marginal LP with fixed tie-breaking (measurable via finitely many linear inequalities), and lift by independent sampling from conditional laws inside selected cells. Integrating the squared cost and letting $\eta\downarrow 0$ yields the RMS combination (product kernels for independent copies). Two Gaussians of covariance $s^2I$ and mean gap $v$ have TV distance $\le|v|/s$ by integrating the absolute directional density derivative along the segment; averaging over a coupling and Cauchy--Schwarz finishes the proof.
\end{proof}

\subsection{Uniform Derivatives Along Both Flows}\label{sub:app_der}

Write $P_m=(C(m+1))^{C(m+1)}$ throughout (increasing the absolute $C$ a bounded number of times). All RMS norms are at fixed time, $\|\cdot\|_{F,2}$ denotes the RMS Frobenius norm, and a \emph{split} unfolds tensor slots into a matrix with a nonempty set on each side (using Euclidean operator norm).

Let $g=\nabla F$ have Lipschitz constant $\le\lambda\in(0,1]$, $F\in C^2$, $0<r\le 1$, $L=\lambda r$, $l=rL\le 1/2$, and $D(x)=\sqrt{d}+|g(x)|$. Write
\[
 Z\sim\nu_{x,r}(dz)\propto e^{-|z|^2/2-F(x+rz)}\,dz,\qquad f(z)=g(x+rz),\qquad u_{x,r}=\E f(Z).
\]
The mode $z_0=-rg(x+rz_0)$ satisfies $|z_0|\le 2r|g(x)|$, and curvature $\ge 1-l$ gives $\E|Z-z_0|^2\le 2d$, so $\|Z\|_2+\|f(Z)\|_2\le CD(x)$. For independent $N\sim\Ncal(0,I)$, $0\le\rho<1$, $a=1-\rho^2$, put $\xi_\rho=\mathcal{L}(\rho Z+\sqrt{a}\,N)=e^{-H_\rho}\,dy$ and $M_\rho(y)=\E[f(Z)\mid\rho Z+\sqrt{a}\,N=y]=u_{x+r\rho y,r\sqrt{a}}$. Integration by parts gives $\E[Z\mid y]=\rho y-arM_\rho(y)$, $\nabla H_\rho=y+r\rho M_\rho$, and $U_q=\rho^{-q}\nabla^q M_\rho$ ($q\ge 1$, symmetric for $q=1$).

\begin{applemma}[Spatial cumulant and split bounds]\label{lem:spatial_der}
Smoothly extending through $\rho=0$, for every nontrivial tensor split,
\begin{equation}\label{eq:der1}
 |U_q|_{\mathrm{split}}\le P_q L\,a^{-(q-1)/2}\quad(q\ge 1),\qquad
 |\nabla^h\nabla H_\rho|_{\mathrm{split}}\le P_h a^{-(h-1)/2}\quad(h\ge 1).
\end{equation}
\end{applemma}
\begin{proof}
The conditional law of $Z\mid y$ has Hessian in $[(a^{-1}-l)I,(a^{-1}+l)I]$, hence PI constant $\le 2a$ (Lemma~\ref{lem:curvature}); pushing forward to $S=(Z,f(Z)/L)$ gives PI constant $\le 4a$. Defining $P_j^A$ by $j$ derivatives at $0$ of $e^{t\cdot S}/\E e^{t\cdot S}$, for any order-$j$ tensor $T$, $T:P_j^A$ has zero mean for every spatial derivative below order $j$ and $j$-th derivative $j!\operatorname{Sym}T$, so iterating PI componentwise yields $\|T:P_j^A\|_2\le(4a)^{j/2}j!|T|_F$. Mixed derivatives of $\mathcal{G}(t,v)=\E e^{(t+v)\cdot S}/(\E e^{t\cdot S}\E e^{v\cdot S})$ are cross moments obeying the product bound across the $(t,v)$ split by Cauchy--Schwarz. Expanding $\log\mathcal{G}$ at total order $n$, every factor $\mathcal{G}-1$ receives slots on both sides ($\le n^{n+1}$ assignments, factorial product $\le n!$), bounding joint cumulants across every split by $P_n a^{n/2}$. Differentiating in the linear tilt $\rho y/a$ gives $U_q=a^{-q}\operatorname{cum}(f,Z,\dots,Z\mid y)$ ($q$ copies of $Z$), proving~\eqref{eq:der1} and smooth extension through $\rho=0$ (conditional moments and derivatives have polynomial growth in $y$ on compact $\rho$-intervals by $|z_0(y)|\le 2(|y|+r|g(x)|)$, justifying all integrations by parts below).
\end{proof}

Use the adjoint $\nabla^*V=-\partial_i V_{\dots i}+(\partial_i H_\rho)V_{\dots i}$. Consider a formula $E$ built from leaves $U_q/L$ via slot permutations, single-slot contractions (leaving $\ge 1$ slot on each operand), and adjoint divergences, with every intermediate tensor having $\ge 2$ free slots. Assign leaf weight $q-1$, add weights under contraction, and add~$1$ under divergence. Let $n$ be the sum of all leaf arities $q+1$ plus total divergences and contractions.

\begin{applemma}[Single-trace integrated expression estimate]\label{lem:int_expr}
For total weight $w$ and integer $j\ge 0$,
\begin{equation}\label{eq:der2}
 \|\nabla^j E\|_{F,2}\le\sqrt{d}\,P_{n+j}\,a^{-(w+j)/2}.
\end{equation}
\end{applemma}
\begin{proof}
Expand $\|\nabla^j E\|_{F,2}^2$ as an integral of two copies joined on matching slots. Cut one edge, leaving its coordinate open at both ends, and linearly order the two vertices from cut input to cut output. Maintain a linear order of current vertices (spatially differentiated subexpressions or score derivatives, keeping incoming derivatives on the outside) in which every vertex has at least one incoming and one outgoing edge (including cut ends), with all uncut edges directed forward:
\begin{itemize}\setlength{\itemsep}{1pt}
 \item A contraction with exterior derivatives splits by Leibniz into two consecutive vertices joined by the contracted edge; since each operand inherits $\ge 1$ external slot, one can place an operand with an incoming slot first and a different operand with an outgoing slot last, the connecting edge supplying any missing type.
 \item At $\nabla^j\nabla^*V$, commuting derivatives yields $\nabla^*(\nabla^j V)$ plus commutators contracting $\nabla^h\nabla H_\rho$ ($h\ge 1$) with $\nabla^{j-h}V$, split consecutively as above.
 \item For the main term $\nabla^*(\nabla^j V)$, integrate by parts \emph{against the entire complementary product}: each summand applies a new exterior derivative to one distinct current vertex, adding a forward-oriented edge between that vertex and $\nabla^j V$ (no self-edge; cut ends remain fixed).
\end{itemize}
After processing all operations, every vertex is a derivative of a leaf or a positive-order score derivative. Reading the linear order as a matrix composition (carrying pending indices via identities) uses a nontrivial split at every vertex; closing the single cut takes one $d\times d$ trace, costing at most $d$ times the product of split bounds. Charging each vertex its weight plus exterior derivatives (score of order $h$ gets charge $h-1$) is invariant under contraction splits and main-term integration by parts, and decreases by~$2$ at commutators, giving total power at most $a^{-(w+j)}$ for the squared norm.

For term multiplicity, let $s=n+j+1$. In a deterministic processing order there are $O(s)$ operations (at each divergence choose main term + $O(s)$ target, or commutator). Labeling all initial and newly created exterior derivatives ($O(s)$ labels) and recording each label's final leaf or score vertex ($O(s)$ destinations) uniquely determines every Leibniz and commutator subset partition by descent, giving at most $(Cs)^{Cs}$ summands. Applying~\eqref{eq:der1} (using $\nabla^v U_q=\rho^v U_{q+v}$) contributes another $(Cs)^{Cs}$; taking square roots proves~\eqref{eq:der2}.
\end{proof}

\begin{applemma}[Probability-time material derivatives]\label{lem:mat_der}
The transport $Y_\rho'=-rM_\rho(Y_\rho)$ carries $\xi_{\rho_0}$ to $\xi_\rho$ in either direction. With $\mathcal{D}=\partial_\rho-rM_\rho\cdot\nabla$, the material identities of \citet[Lemma~4.1]{openai} hold:
\begin{align*}
 \mathcal{D}M&=\nabla^*U_1,\qquad
 (\mathcal{D}U_q)_{i,I}=(\nabla^*U_{q+1})_{i,I}+2r\rho\sum_{\emptyset\ne S\subseteq I}(U_{|S|})_{k,S}(U_{q-|S|+1})_{i,k,I\setminus S},\\
 \mathcal{D}(\nabla^*V)&=\nabla^*(\mathcal{D}V)+r\nabla^*((DM_\rho)V).
\end{align*}
Fix $0<R<1/2$, $b_*=\sqrt{1-R^2}$, let $T_\rho$ transport time $\rho$ to $b_*$, $Y_\rho=T_\rho^{-1}$, and $B_\rho(y)=DT_\rho(Y_\rho(y))$ (satisfying $B'=r\rho BU_1$, $B_{b_*}=I$, $\|B\|_{\op}\le C$). Then for every $m\ge 1$ (under $\xi_\rho$ and $\xi_{b_*}$ respectively),
\begin{equation}\label{eq:der3}
 \|\mathcal{D}^m M\|_2\le P_m L\sqrt{d}\,a^{-m},\qquad
 \|B_\rho^{(m)}\|_{F,2}\le P_m l\sqrt{d}\,a^{-m}.
\end{equation}
\end{applemma}
\begin{proof}
The continuity equation follows from $\E[(Z-\rho Y)/a\mid Y]=-rM_\rho(Y)$, and the three material identities follow by differentiating $\E[f(Z)\phi(Y)]$ (using $\Cov(f,Z\mid Y)/a=U_1$), spatially differentiating and dividing by $\rho^q$, and testing against transported scalar functions ($\mathcal{D}\nabla\phi=r(DM_\rho)\nabla\phi$). For $\mathcal{D}^m M$, keep the outermost divergence separate: after $m-1$ derivatives, its interior consists of expressions of weight $\le 2(m-1)$ with factor $L$ times powers of $l\le 1$ and monomials in $\rho$; two integrations by parts give $\|\nabla^*V\|_{F,2}\le C(\|V\|_{F,2}+\|\nabla V\|_{F,2})$, and applying~\eqref{eq:der2} ($j=0,1$) bounds each term. For $B_\rho^{(m)}$, keep the undifferentiated $B$ on the left (using $\|BE\|_F\le C\|E\|_F$ and~\eqref{eq:der2} on the transported marginal; every term has $\ge 1$ factor $l$ and weight $\le 2m$). Giving each jet derivative slot a persistent label and recording its final jet leaf bounds the sum of absolute numerical coefficients by $(Cm)^{Cm}\le P_m$, proving~\eqref{eq:der3}.
\end{proof}

\begin{applemma}[Stationary representation and trajectory derivatives]\label{lem:stat_der}
For any transport $T$ between times in $[0,b_*]$ and kernel $K(y)^\top=\int_0^{b_*}B_\rho(y)U_1(\rho,Y_\rho(y))\,d\rho=r^{-1}\int_0^{b_*}B_\rho'(y)\rho^{-1}\,d\rho$, with $\xi_*=\xi_{b_*}$, $M_*=M_{b_*}$, and $u=u_{x,r}$,
\begin{align}
 |\nabla^j(T-\mathrm{id})|_{\mathrm{split}}&\le P_j lR^{-(j-1)}\quad(j\ge 1),\label{eq:der4}\\
 \nabla^*_{\xi_*}K=M_*-u,\qquad |\nabla^j K|_{\mathrm{split}}&\le P_{j+1}LR^{-j}\quad(j\ge 0).\label{eq:der5}
\end{align}
With $s=\sigma/2>0$, the flow $\dot{Y}=-K(Y)^\top G/s$, $\dot{G}=(M_*(Y)-u)/s$ preserves $\xi_*\otimes\Ncal(0,I)$, has velocity RMS $\le C(L/s)\sqrt{d}$, and satisfies
\begin{equation}\label{eq:der6}
 sG_0+\int_0^1 M_*(Y_t)\,dt=u+sG_1\sim\Ncal(u,s^2 I).
\end{equation}
More generally, consider a stationary flow with invariant density proportional to $e^{-H}$, Gaussian tails, smooth fields and derivatives of polynomial growth. Suppose its Lie derivative is $\mathcal L=\nabla^* A\nabla$. In splits isolating one slot assume $|\nabla^v\nabla H|_{\mathrm{split}}\le P_v R^{-(v-1)}$ for $v\ge1$ and $|\nabla^v A|_{\mathrm{split}}\le P_{v+1}\alpha R^{-v}$ for $v\ge0$. If $|\nabla^v\phi|_F\le P_v a_0\sqrt d\,R^{-v}$ for $v\ge1$, then
\begin{equation}\label{eq:der7}
 \|d^m\phi/dt^m\|_2\le P_m a_0\sqrt{d}\,(\alpha R^{-2})^m\quad(m\ge 1).
\end{equation}
\end{applemma}
\begin{proof}
The first state derivative has norm at most $e^{Cl}$ and differs from the identity by at most $Cl$. For $j\ge2$, variation of constants removes the linear term with propagator norm at most $e^{Cl}$. The remaining terms apply a velocity derivative of arity $p\ge2$ to state derivatives of positive orders summing to $j$. Recursion gives trees with $j$ labeled leaves and at most $j-1$ internal nodes. Summing over internal nodes gives $\sum(p-1)=j-1$ and $\sum p\le2j-2$. The ordered tree and leaf labels determine all partitions, giving at most $(Cj)^{Cj}$ choices. Each integration interval has length at most one. Each node costs $P_p l R^{-(p-1)}$ by~\eqref{eq:der1}, and single contractions multiply split bounds by orienting the joining index to keep both sides nonempty. The product of the $P_p$ factors and the tree count fit $P_j$ after enlarging its absolute constant. This proves~\eqref{eq:der4} in either direction.

Differentiating $\E_{\xi_\rho}[M_{\rho,i}\phi(T_\rho)]$ and integrating in $\rho$ yields $\nabla^*_{\xi_*}K=M_*-u$, and the chain and product rules with~\eqref{eq:der1},~\eqref{eq:der4} give~\eqref{eq:der5}. Weighted divergence of the $(Y,G)$ flow vanishes by~\eqref{eq:der5}, proving stationarity and~\eqref{eq:der6}. Its Lie derivative has skew blocks $A_{YG}=K^\top/s$, $A_{GY}=-K/s$ and zero diagonal blocks.

For~\eqref{eq:der7}, start with $\nabla^j\mathcal L^i\phi$ at $(j,i)=(0,m)$. Set $V=A\nabla\mathcal L^{i-1}\phi$ and commute $\nabla^j$ through $\nabla^*$. For the leading term ($h=0$), the Frobenius divergence bound uses $\nabla^j V$ or $\nabla^{j+1}V$. Each commutator uses an order-$h$ score derivative ($h\ge1$) times $\nabla^{j-h}V$. Assign $v$ derivatives on $V$ to $A$. Isolating the contracted slot multiplies the remaining Frobenius norm by the one-slot bounds. The next order $j'$ is respectively $j+1-v$, $j+2-v$ or $j-h+1-v$, always at least one. Each step costs at most $R^{-(h+v)}$ in powers of $R^{-1}$, with $h+v+j'\le j+2$. Hence $\sum(h+v)+j_{\rm end}\le2m$. Each step has at most $C(2m+2)^2$ choices of types and orders, with binomial multiplicity at most $(2m+2)^{h+v}$. These counts and the derivative factors for $A$, the score and the final observable fit $P_m$ after enlarging its constant. Stationarity gives~\eqref{eq:der7}.

For~\eqref{eq:der6} use $\alpha=L/s$ and $a_0=1$ for the state or $a_0=L$ for $M_*$. The harmonic flow $\dot W=P$, $\dot P=-\nabla H_\rho(W)$ at fixed $\rho\le b_*$ preserves $\xi_\rho\otimes\Ncal(0,I)$ with constant skew blocks $-I,I$. Use $\alpha=1$ and $a_0=L$ for $M_\rho$ or $a_0=l$ for $T_\rho-\mathrm{id}$. Equations~\eqref{eq:der1},~\eqref{eq:der4},~\eqref{eq:der5} imply the hypotheses, with a factor $\sqrt d$ to convert a one-slot split to Frobenius norm and a constant for the two blocks.
\end{proof}

\subsection{Polynomial-Size Numerical Circuits}\label{sub:app_cir}

For large integer $k$, set $\delta=\lambda=k^{-A_*k}$, $R=\delta^t$ with $1/(300000k)\le t\le b/900$ and $4/5\le b\le k$, $b_*=\sqrt{1-R^2}$, $\psi=R^4$, $m=k^4$, $N_p=100k$, and $h_0=k^{-u_0}$ (where $u_0$ is a sufficiently large absolute integer from Lemma~\ref{lem:mat_der}--\ref{lem:stat_der} so $P_{m+1}(4h_0)^m\le k^{-10m}$). Let $P=k^{C_0}$ ($C_0\ge 10$ chosen independently of $A_*$, covering $u_0$ and $P_{m+1}$'s constant) and fix $A_*=10^{12}\,C_0$, so $|\log R|\le k^3$, $P_{m+1}R^{2m}\le k^{-10m}$, $P\delta^b R^{-4}\le\delta^{3/4}$, and $((2L/\sigma)R^{-2})^m\le\delta^{3m/4}$, where $L/\sigma\le\delta^b$ in a mean call. For any fixed $c_1,c_2\ge0$, $k^{c_1}k^{-10m}R^{-c_2}\le\delta^{40k}$ for sufficiently large $k$.

\begin{applemma}[Chebyshev--Lobatto Picard circuit interface]\label{lem:cir_interface}
Suppose $0<r\le 1$, $l\le\delta^b$ ($b\ge 4/5$), and for a mean call also $L/\sigma\le\delta^b$. There exist two acyclic deterministic affine circuits using mathematical conditional means $u_{E_i,r_i}$ ($r_i=r\tau_i$, $\tau_i=\sqrt{1-\rho_i^2}\ge R/\sqrt{5}$) as inputs:
\begin{itemize}\setlength{\itemsep}{1pt}
 \item \emph{Sample circuit} ($\eta\in[R,1]$, anchor $y\sim\Ncal(0,I)$): outputs within $\delta^{10k}D(x)$ in $W_2$ of $\nu_{x,r}*\Ncal(0,\eta^2 I/4)$, with free output $y/\rho_e$ ($\rho_e=(1+\eta^2/4)^{-1/2}$), $\rho_i\le\rho_e$, $(\ell_i,m_i)=(\rho_i,0)$, center coefficient bound $A=Pr^2$, and output bound $A_f=Pr$.
 \item \emph{Mean circuit} (independent anchors $y\sim\xi_*$, $G\sim\Ncal(0,I)$): outputs within $\sigma\delta^{10k}D(x)$ in $W_2$ of $\Ncal(u_{x,r},\sigma^2 I/4)$, with free output $\sigma G/2$, $\rho_i\le b_*$, $(\ell_i,m_i)=(\rho_i,0)$ or $(\rho_i\cos z,\rho_i\sin z)$ ($0\le z\le\psi$), immediate output terms having $\rho_i=\ell_i=b_*$, center bound $A=P[(r/\sigma)R^{-4}+r^2]$, and output bound $A_f=P$.
\end{itemize}
Each center's free term is $x+r(\ell_i y+m_i G)$. Stopping expansion at earlier means, each row $b_0+\sum_i a_i u_{E_i,r_i}$ has at most $P$ terms and satisfies $\sum_i|a_i|\le A'$, where $A'=A$ for a center and $A'=A_f$ for the output.
\end{applemma}
\begin{proof}
\emph{Interpolation.} On each cell use $m=k^4$ Chebyshev--Lobatto nodes (uniform interpolation norm $\le 2m$, first/second derivative row sums $\le 2m(2m^2/\ell)^j$ by Markov's inequality). On the first cell of the kernel integral, prescribe derivative~$0$ at the left endpoint using $m-1$ Lobatto values plus a multiple of $(1-x^2)U_{m-3}^{\mathrm{Ch}}(x)$, preserving derivative bounds $P\ell^{-j}$ and reproducing exactly the polynomials of degree $<m$ whose left endpoint derivative vanishes. Partition probability time uniformly in $-\log(1-\rho)$ with mesh $h_0$ ($\le C(1+h_0^{-1}(1+|\log R|))$ cells, $\ell\le 2h_0(1-\rho)$, and $\ell\ge ch_0(1-\rho)$ on $[0,b_*]$); quadrature row sums are $\le P$. Taylor's integral remainder bounds interpolation error and its first two derivatives by $PH\ell^{m-j}$.

\emph{Probability transport.} Starting from $v$ at all nodes, $N_p=100k$ Picard iterations $y_i^{[a+1]}=v-r\sum_j w_{ij}M_{\rho_j}(y_j^{[a]})$ obey $e_{a+1}\le Ple_a+PP_m(2h_0)^m l\sqrt{d}$ ($e_0\le CrD(x)$) by~\eqref{eq:der3}, yielding error $\le l\sqrt{d}\,\delta^{40k}+(Pl)^{N_p}CrD(x)$ and deterministic Lipschitz constant $\le 2$ in $v$ ($\le Pl$ for the correction). Running $0\to\rho_e$ and dividing by $\rho_e\ge 2/\sqrt{5}$ gives the sample circuit.

\emph{Stationary velocity.} Integrating the derivative of the kernel interpolant against $1/\rho$ gives weights $q_i$ ($\sum|q_i|\le P$) approximating $\int_0^{b_*}B_\rho'G\,d\rho/\rho$ from $C_\rho G=(B_\rho-I)G$ to RMS error $\le\delta^{40k}l\sqrt{d}$ (using~\eqref{eq:der3}, independence of $G$, and vanishing first-derivative error $(B_{\mathrm{interp}}-B)'(0)=0$ on the first cell, which bounds the $1/\rho$ integrand via MVT and the $j=2$ error bound). Compute $C_\rho G=((T_\rho-\mathrm{id})(W_z))'_{z=0}$ via backward probability transport $b_*\to\rho$ to get $\widehat{Y}$, $N_p$ harmonic Picard iterations $W_i^{[a+1]}=\cos z_i\widehat{Y}+\sin z_i G-r\rho\sum_j w_{ij}^{\sin}M_\rho(W_j^{[a]})$ on $[0,\psi]$, forward probability transport $\rho\to b_*$ (keeping correction $\mathrm{corr}_{\rho i}$), and angle differentiation weights $d_i$ ($\sum|d_i|\le P/\psi$). By~\eqref{eq:der7}, value errors before differentiation are $\le P[l\sqrt{d}\,\delta^{40k}+(Pl)^{N_p}rD(x)]$ and each correction is $Pl$-Lipschitz in $(y,G)$. Setting $\widehat{v}_Y=-(rs)^{-1}\sum_{i,j}q_i d_j\mathrm{corr}_{\rho_i j}$ and $\widehat{v}_G=(M_*(y)-M_0)/s$ ($s=\sigma/2$) achieves stationary RMS error $\le\delta^{30k}D(x)$ and global Lipschitz constant $PR^{-4}L/\sigma$.

\emph{Outer Picard iteration.} On $[0,1]$, $N_p$ iterations $Z_i^{[a+1]}=Z_0+\sum_j w_{ij}\widehat{v}(Z_j^{[a]})$ from $Z_0=(y,G)$ contract by $PR^{-4}L/\sigma\le\delta^{3/4}$ with quadrature error $\le PP_{m+1}\sqrt{d}((L/s)R^{-2})^{m+1}$ by~\eqref{eq:der7}, giving nodewise RMS error $\le\delta^{20k}D(x)$. Return $\widehat U=sG+\sum_j w_j M_*(\widehat Y_j)$ with final positions $\widehat Y_j$ and full quadrature weights $w_j$. Coupling to~\eqref{eq:der6} with the same anchors,~\eqref{eq:der7} and $\Lip(M_*)=O(L)$ give
\[
 \frac{\|\widehat U-(u+sG_1)\|_2}{\sigma}
 \le \frac{P L}{\sigma}\left[P_m\sqrt d\,((L/s)R^{-2})^m+\delta^{20k}D(x)\right]
 \le\delta^{10k}D(x).
\]

\emph{Coefficient sums.} Expanding to earlier means crosses at most one forward, harmonic, backward and outer update, each starting from its anchor. The first three cost at most $Pr$ each and the last $PR^{-4}/\sigma$ since the forward correction cancels $1/r$ in $\widehat v_Y$. Scaling by $r\rho_i$ gives $A$, and the final quadratures give $A_f$.
\end{proof}

% =========================================================================
% APPENDIX I: INDEPENDENT-CENTER SLOT REPLICATION TREE
% =========================================================================
\section{Independent-Center Slot Replication Tree (Completion of Theorem~\ref{thm:local_main})}\label{app:rep}

This appendix compiles the mathematical circuits of Lemma~\ref{lem:cir_interface} into concrete gradient calls using independent center copies per Gaussian slot, completing the proof of Theorem~\ref{thm:local_main}. Fix large integer $k$, $P=k^{C_0}$, $A_*=10^{12}\,C_0$, and $\lambda=\delta=k^{-A_*k}$.

\subsection{Recursive Routines, Shift Vectors, and Slot Weights}

We construct two routines $M(x,r,\sigma)$ and $S(x,r,\eta)$ indexed by precision labels $(b,p)$ with a deterministic sequence of vector seed slots (filled by independent standard Gaussians in standalone use) and a single absolute constant $C_*$:
\begin{itemize}\setlength{\itemsep}{1pt}
 \item $M(x,r,\sigma)$ under size condition $\max\{l,L/\sigma\}\le\delta^b$: standalone $W_2$ error $\le C_*\sigma\delta^p D(x)$ from $\Ncal(u_{x,r},\sigma^2 I)$.
 \item $S(x,r,\eta)$ under $l/\eta\le\delta^b$, $0<\eta\le 1$: before adding its independent final reserve $\eta G_2/2$, standalone $W_2$ error $\le C_*\delta^p D(x)$ from $\nu_{x,r}*\Ncal(0,\frac{3}{4}\eta^2 I)$ (so full $S$ has the same error from $\nu_{x,r}*\Ncal(0,\eta^2 I)$).
\end{itemize}
Start at the root $S(0,1,1)$ with $(b,p)=(1,k)$. When $p\le b$, use the terminal formulas (with fresh seed slots):
\begin{equation}\label{eq:rep1}
 M=g(x+rZ)+\sigma G,\qquad S=Z-rg(x+rZ)+\frac{\sqrt{3}}{2}\eta G_1+\frac{1}{2}\eta G_2.
\end{equation}

Each routine has a shift vector $v$ depending only on scalar parameters: shifting the center by $\Delta$ while shifting each slot $a$ by $v_a\Delta/r$ preserves all physical queries, leaves $M$ unchanged, and decreases $S$ by $\Delta/r$ identically on every seed array. Slots with $v_a\ne 0$ are \emph{shifted slots} and carry nonnegative integer weights $w_a$ and influences $I_a=(|v_a|/r)\Lip_a(\text{output})$ (uniform in center and all other slots). With remaining routine height $h'$ (zero at terminals), $U_{h'}=P^{20h'}$, $H=10000k$ ($U=P^{20H+20}\le\delta^{-1/1000}$), and $z=P^{-30}$, we inductively maintain $\max_a|v_a|\le 2$ and
\begin{equation}\label{eq:rep2}
\begin{aligned}
 M:&\quad I_a\le P^8 U_{h'}\lambda\delta^{w_a/4},\qquad \sum_{a:v_a\ne 0} z^{w_a}\le P^2,\\
 S:&\quad I_a\le 4/r\text{ on one weight-$0$ principal slot},\\
   &\quad I_a\le P^{12} U_{h'}r\lambda\delta^{w_a/4}\text{ on others},\qquad \sum_{a:v_a\ne 0} z^{w_a}\le P^5.
\end{aligned}
\end{equation}
At terminal calls, shift only $Z$ with $v_Z=-1$ and $w_Z=0$ (principal slot in $S$), satisfying~\eqref{eq:rep2}.

\subsection{Nonterminal Construction via Independent Center Copies}

In a nonterminal mean parent $M$, set $s_b=b-4/5-p/(16k)$, $t=s_b/1000$, $R=\delta^t$, and $b_*=\sqrt{1-R^2}$. Use Lemma~\ref{lem:cir_interface}'s mean circuit with momentum $G\sim\Ncal(0,I)$ and position supplied by $b_*$ times a child $S$ with the same $(x,r)$, $\eta=R/b_*$, and inherited $t$ (at the root $S$, take $t=(1-4/5-1/16)/1000$). In sample calls, use the sample circuit with free Gaussian position.

To evaluate any affine expression $b_0+\sum_i a_i u_{E_i,r_i}$ inside the parent's circuit at target noise $n$ and integer cost $T$ (starting at the output with $T=0$, $n=\sqrt{3}\,\sigma/2$ in $M$, $n=\eta/\sqrt{2}$ in $S$; $A'=A_f$ at output, $A'=A$ at centers), set
\[
 \sigma_i=\frac{n}{PA'},\qquad n_i=\frac{r_i}{2k^2},\qquad g_b=\max(1,\lfloor b\rfloor),\qquad J=1000k,
\]
and assign child labels relative to the parent routine as follows:
\begin{itemize}\setlength{\itemsep}{1pt}
 \item $S$ position anchor in $M$: $(b-10t,\ p-g_b/16)$;
 \item Mean term at $T=0$ in $M$: $(b+t/2,\ p)$; \quad Mean term at $T=0$ in $S$: $(b-t,\ p)$;
 \item Mean term at $0<T\le J$: $(b-10t,\ p-T/16)$.
\end{itemize}
For term $i$, build child $M$ of scale $r_i=r\tau_i$, noise $\sigma_i$, and its assigned labels, recursively determining its shift vector $v$ and weights $w_a$. Run this child at center~$0$, giving unshifted slots fresh $\zeta_a\sim\Ncal(0,I)$ and each shifted slot $a$ the input
\begin{equation}\label{eq:rep3}
 T'=T+g_b+w_a,\qquad a_*=\sqrt{1-\frac{v_a^2}{4k^4}},\qquad \mathrm{input}_a=a_*\zeta_a-\frac{v_a}{r_i}\widehat{E}_{ia},
\end{equation}
where for $T'\le J$, $\widehat{E}_{ia}$ is a \emph{fresh independent evaluation} of $E_i$ at cost $T'$ and noise $n_i$ (using the same parent anchors), and for $T'>J$, $\widehat{E}_{ia}$ is the free part of $E_i$ plus $n_i\widetilde{G}$. Distinct slots use disjoint private seeds conditional on the parent anchors. Letting $Q_i$ be child $i$'s output, return
\begin{equation}\label{eq:rep4}
 b_0+\sum_i a_i Q_i+\left(n^2-\sum_i a_i^2\sigma_i^2\right)^{\!1/2} G_E,
\end{equation}
with fresh $G_E\sim\Ncal(0,I)$. Lemma~\ref{lem:cir_interface} gives $\sum_i|a_i|\sigma_i\le A'n/(PA')=n/P$, so $\sum_i a_i^2\sigma_i^2\le n^2/P^2$. In $S$, add the reserve $\eta G_2/2$ separately at the end. If every copy $\widehat{E}_{ia}$ were $E_i+n_i Z_a$ with independent standard $Z_a$, then~\eqref{eq:rep3} has independent standard Gaussian noise of variance $a_*^2+v_a^2/(4k^4)=1$ and deterministic shift $-v_a E_i/r_i$, identifying the child output with its exact standalone law at $E_i$.

\subsection{Termination, Size Conditions, and Simultaneous Induction}

\begin{applemma}[Label bounds and finite height $H=10000k$]\label{lem:rep_term}
Every nonterminal call satisfies
\begin{equation}\label{eq:rep5}
 \frac{1}{300000k}\le t\le\frac{b}{900},\qquad \frac{4}{5}<b<p\le k,
\end{equation}
every root-to-leaf path has length at most $H=10000k$, total decreasing-edge cost $\sum T+\sum g_b\le 16k+J$, total $\sum t<6k$, and every reached scale satisfies $r\ge\delta^{8k}$. Hence the routine tree is finite and defined bottom-up independently of random vectors or oracle replies.
\end{applemma}
\begin{proof}
Every positive $T$ satisfies $T\ge g_b\ge 1$, so every decreasing edge (anchor or positive cost) drops $p$ by at least $1/16$, allowing at most $16k$ decreasing edges and at most $16k+1$ direct sample-to-mean edges. Grouping each anchor edge with the following sample edge: a direct mean-to-mean edge multiplies surplus $s_b$ by $1+1/2000$; an indirect mean edge sends $s_b\mapsto 0.99 s_b+T/(256k)$; an anchor sends $s_b\mapsto 0.99 s_b+g_b/(256k)$, and after the next sample edge surplus is $\ge 0.98 s_b+g_b/(256k)$. Since the root starts with surplus $11/80$ and retains $\ge 0.99$ of it on its first transition, every nonterminal has $s_b\ge 1/(256k)$ and $b>4/5$ (terminals also have $b>4/5$), establishing~\eqref{eq:rep5} and $\eta=R/b_*\in[R,1]$.

If a nonterminal prefix has $n_+$ direct mean-to-mean edges, then $k\ge s_b\ge(11/80)(0.98)^{16k+2}(1+1/2000)^{n_+}$, forcing full path length $\le H=10000k$ for large $k$. Moreover, decreasing-edge costs satisfy $\sum T+\sum g_b\le 16k+J$ (allowing one last overshoot), $\sum g_b\le 17k$, and $b\le 2g_b$ gives $\sum b\le 34k$ on decreasing edges and $\le 34k+1$ on direct sample edges, hence $\sum t\le(68k+1)/900$ off direct mean edges. Since the last $b\le 2k$ and direct edges gain $t/2$, total $\sum t<6k$, so $\tau_i\ge R/\sqrt{5}$ gives $r\ge\delta^{6k}5^{-H/2}\ge\delta^{8k}$.
\end{proof}

\begin{applemma}[Child size conditions]\label{lem:rep_size}
Every reached child satisfies its assigned size condition, with $\sigma\ge\delta^{9k}$, and in all positive-cost uses,
\begin{equation}\label{eq:rep6}
 \lambda A\le 2P\delta^b R^{-4}\le\delta^{0.99b},\quad
 \frac{L_i}{\sigma_i}\le\frac{2\sqrt{5}\,k^2 P\lambda A}{R}\le\delta^{b-10t},\qquad
 \frac{b}{2}\le g_b\le\frac{5b}{4},\qquad
 P^{40}\lambda A\le\delta^{g_b/4+1/3}.
\end{equation}
\end{applemma}
\begin{proof}
At the root $l=\delta$. A direct mean term in $M$ gains $R$ in $L$ and $R^2$ in $l$ with $\sigma/\sigma_i\le 2P^2\le R^{-1/2}$; a direct term in $S$ obeys $L_i/\sigma_i\le 2P^2 l/\eta$; the anchor obeys $l/\eta\le l/R$. For a positive-cost term, expression noise is $r\tau_{\mathrm{prev}}/(2k^2)$ with $\tau_{\mathrm{prev}}\ge R/\sqrt{5}$ and $4\sqrt{5}\,k^2 P^2\le R^{-5}$, proving~\eqref{eq:rep6} (also $l_i\le l$, $\sigma_i\le\sigma$ in $M$, $\sigma_i\le 1/r$ in $S$, and $L/\sigma\le 1$ gives $\sigma\ge\delta^{9k}$; finally $0.99b-g_b/4\ge 0.6775b$).
\end{proof}

\begin{applemma}[Simultaneous translation, weight-profile, and slot-Lipschitz induction]\label{lem:rep_ind}
All shift vectors satisfy $\max_a|v_a|\le 2$, the translation identities hold, and~\eqref{eq:rep2} holds for every node in the routine tree.
\end{applemma}
\begin{proof}
Assume the claims for all routine children. Call the number of enclosing terms in the parent circuit the expression depth $j$ ($j=0$ for immediate output terms).

\emph{Translation identity.} In nonterminal $S$, shift the principal slot by $-\rho_e\Delta/r$. In $M$, use the anchor $S$'s shift plus extra coefficient $-2R/b_*$ on its unshifted reserve (which has std $R/(2b_*)$, moving the position anchor by $-(b_*+R^2/b_*)\Delta/r=-\Delta/(b_* r)$ without changing anchor queries). Every center free term moves by $\kappa_i\Delta$, where $\kappa_i=1-\rho_e\ell_i$ ($S$) or $\kappa_i=1-\ell_i/b_*$ ($M$), satisfying $0\le\kappa_i/\tau_i\le 1$ (and $\kappa_i=0$ at $T=0$ in $M$). Assigning each fresh $\zeta_a$ in~\eqref{eq:rep3} the shift coefficient
\begin{equation}\label{eq:rep8}
 \frac{\kappa_i v_a}{\tau_i a_*}
\end{equation}
makes every copy $\widehat{E}_{ia}$ move by exactly $\kappa_i\Delta$ (ascending from free expressions), canceling the center shift in~\eqref{eq:rep3} so all child inputs at center~$0$ are invariant. Inductively $\max_a|v_a|\le(1-k^{-4})^{-h'/2}<2$ since $h'\le H=10000k$.

\emph{Weight profile.} Give each nonzero~\eqref{eq:rep8} weight $T+w_a$; in $S$ give the principal slot weight~$0$; in $M$ give the anchor principal and extra reserve slots weight~$0$, and other shifted anchor slots weight $g_b+w$. From a term of cost $T$, the $z$-mass $\sum z^{T'}$ of next terms via~\eqref{eq:rep3} is at most $z^T P^3 z^{g_b}$, so at depth $j$ total term mass is at most
\begin{equation}\label{eq:rep9}
 P(P^3 z^{g_b})^j.
\end{equation}
Each term adds $\le P^2$ times its mass to shifted slots. In $S$, total mass is $\le 1+P^3/(1-P^3 z)\le P^5$; in $M$, direct terms have $\kappa_i=0$, so total mass is $\le 2+z^{g_b}P^5+P^3(P^3 z)/(1-P^3 z)\le P^2$, preserving the profile bounds in~\eqref{eq:rep2}.

\emph{Slot Lipschitz bounds.} Holding anchors fixed, free centers have position-anchor Lipschitz constant $\le r$. If all copies supplied to a term have constant $\le 2r$, varying slots one at a time yields term Lipschitz constant $\le 2r\sum_{v_a\ne 0} I_a^{\mathrm{child}}\le 2rP^{10}U_{h'-1}\lambda$ (as $\delta^{1/4}\le z$); by~\eqref{eq:rep6}, center corrections contribute $\le 2rP^{10}U_{h'-1}\lambda A\le r$, closing the $2r$ bound. Hence output position-anchor Lipschitz bounds are
\begin{equation}\label{eq:rep10}
 4\quad(S),\qquad 2P^{11}U_{h'-1}L\quad(M),
\end{equation}
proving the principal slot bound in $S$ and the anchor slot bounds in $M$ (weight-$0$ slots give $\le 8P^{11}U_{h'-1}\lambda\le P^8 U_{h'}\lambda$; other anchor slots give $\le 2P^{23}U_{h'-1}^2\lambda l\delta^{w/4}\le P^8 U_{h'}\lambda\delta^{(w+g_b)/4}$). For any nonzero~\eqref{eq:rep8} at expression depth $j$, each enclosing term transmits error by $\le P^8 U\lambda\delta^{w/4}$ and coefficient $\le A$ ($A_f$ at output), yielding influence
\[
 A_f P^8 U_{h'-1}\lambda\delta^{w_a/4}(AP^8 U\lambda)^j\delta^{(T-jg_b)/4},
\]
which obeys~\eqref{eq:rep2} since $AP^8 U\lambda\le\delta^{g_b/4}$ by~\eqref{eq:rep6}.
\end{proof}

\begin{applemma}[Query and seed cap $k^{O(k)}$]\label{lem:rep_cost}
Every execution of the root routine $S(0,1,1)$ makes at most $k^{O(k)}$ gradient queries and uses at most $k^{O(k)}$ seed slots, deterministically.
\end{applemma}
\begin{proof}
By summing~\eqref{eq:rep9} and counting the possible anchor (cost $g_b$), any parent invokes at most $3Pz^{-T}$ immediate children of cost $T$. Every root-to-leaf path has length $\le H=10000k$ and total cost $\le 16k+J$ (Lemma~\ref{lem:rep_term}). There are at most $(J+1)^{H+1}$ cost sequences, each corresponding to at most $(3P)^H z^{-(16k+J)}$ paths, giving $k^{O(k)}$ vertices total; only terminals query $\nabla F$ (once each). Each parent charges at most twice each child's slot count plus $O(1)$ (for cutoff/residual Gaussians), contributing a factor $2^{H+1}$ absorbed into $k^{O(k)}$.
\end{proof}

\begin{applemma}[Recursive $W_2$ error induction; proves Theorem~\ref{thm:local_main}]\label{lem:rep_err}
With an absolute constant $C_*$, every routine satisfies its standalone $W_2$ guarantee. At the root $S(0,1,1)$, adding the independent reserve $\frac{1}{2}G_2$ yields~\eqref{eq:local_thm}.
\end{applemma}
\begin{proof}
At a terminal call~\eqref{eq:rep1}, coupling additive noises identically gives $\|g(x+rZ)-u_{x,r}\|_2\le CLD(x)$ and $\|Z-rg(x+rZ)-(Z+z_0)\|_2\le ClD(x)$, while synchronous comparison of $\nu_{x,r}$ with $\Ncal(z_0,I)$ via Lemma~\ref{lem:curvature} costs $\le Cl\sqrt{d}$; since $p\le b$, both terminal guarantees hold.

For nonterminal $M$, replace its anchor $S$ by the ideal $\xi_*$ via an independent coupling: by~\eqref{eq:rep10} and the anchor child's accuracy, the relative error over $C_*\sigma\delta^p D(x)$ is $\le 2P^{11}U(L/\sigma)\delta^{-g_b/16}=o(1)$. Working under ideal anchors in both formulas, exact circuit centers satisfy $\max_i\|\sqrt{d}+|g(E_i)|\|_2\le CD(x)$ because each free center term minus $x$, namely $r(\ell_i y+m_iG)$, has RMS $\le CrD(x)$ and $\lambda A$ is small by~\eqref{eq:rep6}.

Condition on the anchors and compare against the \emph{full} deterministic circuit of Lemma~\ref{lem:cir_interface}. Let $e_E$ be the conditional $W_2$ error of expression $E$ from its exact value plus $\Ncal(0,n^2I)$. Cutoff copies ($T'>J$) drop a sum of RMS $\le CAD(x)$. For retained terms, couple each supplied copy $\widehat{E}_{ia}$ independently to $E_i+n_i Z_a$ at conditional error $e_{ia}$ (using Lemma~\ref{lem:couple}, disjoint from $\zeta_a$, sharing $\zeta_a$ in~\eqref{eq:rep3}). Replacing inputs costs $\le\sum_{v_a\ne 0} I_{ia} e_{ia}$ and restores the child's standalone law at $E_i$, whose intrinsic error is $\le C_*\sigma_i\delta^{p-T/16}D(E_i)$. Product couplings across disjoint terms and a shared residual in~\eqref{eq:rep4} yield
\begin{equation}\label{eq:rep13}
 e_E\le\sum_i|a_i|\left(C_*\sigma_i\delta^{p-T/16}D(E_i)+\sum_{a:v_a\ne 0} I_{ia} e_{ia}\right).
\end{equation}
Taking RMS over anchors and expanding~\eqref{eq:rep13} (setting $w_{\mathrm{out}}=\sigma$ for $M$ and $1$ for $S$):
\begin{itemize}\setlength{\itemsep}{1pt}
 \item Depth $0$ intrinsic costs total $\le CC_* w_{\mathrm{out}}\delta^p D(x)/P$ since $\sum|a_i|\sigma_i\le n/P$.
 \item At depth $j\ge 1$ and cost $T>0$, descent factors multiply to $\le A_f(AP^8 U\lambda)^j\delta^{(T-jg_b)/4}\le A_f\delta^{T/4}$, and $A_f\sigma_i\le P w_{\mathrm{out}}$, so each occurrence contributes $\le CC_* P w_{\mathrm{out}} D(x)\delta^p\delta^{3T/16}$. Summing over all $T>0$ via~\eqref{eq:rep9} ($\sum z^T\le 2P$) gives total positive-cost error $\le 2P^2 C C_* w_{\mathrm{out}} D(x)\delta^p(\delta^{3/16}/z)=o(1)C_* w_{\mathrm{out}} D(x)\delta^p$.
 \item Dropped cutoff copies ($T'>J$) contribute $\le CA_f D(x)\delta^{T'/4}$ each; summing $\sum z^{T'}\le 2P^3 z^{g_b}$ gives total cutoff error $\le CA_f D(x)\cdot 2P^3(\delta^{1/4}/z)^J\le CA_f D(x)\cdot 2P^3\delta^{J/5}=o(1)w_{\mathrm{out}}D(x)\delta^p$ (since $\sigma\ge\delta^{9k}$, $p\le k$, $J=1000k$).
\end{itemize}
Adding the circuit's ideal variance ($\sigma^2/4+3\sigma^2/4=\sigma^2$ in $M$; $\eta^2/4+\eta^2/2=3\eta^2/4$ in $S$) and numerical discretization error $w_{\mathrm{out}}\delta^{10k}D(x)$ closes the induction with the same absolute $C_*$. Finally, at the root $S(0,1,1)$, convolving the pre-reserve $W_2$ bound $C_*\delta^k D(0)$ with the independent reserve $\Ncal(0,I/4)$ via Lemma~\ref{lem:couple} proves~\eqref{eq:local_thm}.
\end{proof}

\end{document}